\documentclass[journal]{IEEEtran}
\ifdefined\pdfminorversion\pdfminorversion=7\fi

\usepackage[section]{placeins}
\usepackage{enumerate}
\usepackage{xcolor}
\usepackage{amsmath,amssymb,amsfonts,bm}
\usepackage{algorithmic}
\usepackage{graphicx}
\usepackage{algorithm}
\usepackage{array}
\usepackage{booktabs}
\usepackage{flushend}
\usepackage{microtype}
\makeatletter
\@addtoreset{paragraph}{subsection}
\makeatother
\newtheorem{assumption}{Assumption}
\newtheorem{theorem}{Theorem}
\newtheorem{lemma}{Lemma}
\newtheorem{proposition}{Proposition}
\newtheorem{corollary}{Corollary}
\newtheorem{remark}{Remark}
\newcommand{\E}{\mathbb E}
\newcommand{\R}{\mathbb R}
\newcommand{\col}{\operatorname{col}}
\newcommand{\norm}[1]{\left\|#1\right\|}

\newcommand{\calC}{\mathcal C}
\newcommand{\calP}{\mathcal P}
\newcommand{\calD}{\mathcal D}

\newcommand{\bphi}{\bar\phi}
\newcommand{\bx}{\bar x}
\newcommand{\bv}{\bar v}
\newcommand{\Sdep}{\mathcal S_K^{\rm dep}}
\newcommand{\Sint}{\mathcal S_K^{\rm int}}
\newcommand{\Cavg}{\overline{\mathcal C}_K}
\newcommand{\Pavg}{\overline{\mathcal P}_K}

\usepackage[
    colorlinks=true,
    linkcolor=black,
    citecolor=black,
    urlcolor=black,
    bookmarks=true
]{hyperref}
\usepackage[numbers,sort&compress]{natbib}

\hypersetup{pdftitle={VALUE-DFL: Communication-Limited Decentralized Learning for Concrete Crack Detection in Computational Social Systems}}
\begin{document}
\bstctlcite{IEEEcontrol}

\title{VALUE-DFL: Communication-Limited\\{\spaceskip=.20em\relax Decentralized Learning for Concrete Crack Detection}\\in Computational Social Systems}
\author{Mengkai~Zhu\textsuperscript{1}, Mengli~Wei\textsuperscript{1}, Yufei~Huang\textsuperscript{1}, Zhangli~Hu\textsuperscript{2,4}, Zhiqiang~Ge\textsuperscript{1,3,4}, \\
Wenwu~Yu\textsuperscript{1,3}, Duxin~Chen\textsuperscript{1,3,4*}, and Jiaping~Liu\textsuperscript{2,4*}%
\thanks{This work was supported by National Key R\&D Program of China (Grant No. G2025YFF0524100), Jiangsu Provincial Scientific Research Center of Applied Mathematics (Grant No. BK20233002), Fundamental Research Funds for the Central Universities, Natural Science Foundation of Jiangsu Province of China (Grant Nos. BK20253020, BK20253018), CCF-Tencent Rhino-Bird Open Research Fund, and National Natural Science Foundation of China (Grant Nos. 62233004, 62273090, 62673129, T2541017).}%
\thanks{\raggedright\textsuperscript{1}Mengkai Zhu (zhumengkai@seu.edu.cn), Mengli Wei (weimengli@seu.edu.cn), Yufei Huang (220261923@seu.edu.cn), Zhiqiang Ge (zhiqiang.ge@hotmail.com), Wenwu Yu (wwyu@seu.edu.cn), and Duxin Chen (chendx@seu.edu.cn) are with the School of Mathematics, Southeast University, Nanjing 210096, China.}%
\thanks{\textsuperscript{2}Zhangli Hu (zhanglihu@seu.edu.cn) and Jiaping Liu (liujiaping@cnjsjk.cn) are with the School of Materials Science and Engineering, Southeast University, Nanjing 210096, China.}%
\thanks{\textsuperscript{3}Jiangsu Province Scientific Research Center for Applied Mathematics, Southeast University, Nanjing 210096, China.}%
\thanks{\textsuperscript{4}State Key Laboratory of Major Infrastructure Engineering Materials, Southeast University, Nanjing 210096, China.}%
\thanks{\textsuperscript{*}Duxin Chen and Jiaping Liu are the corresponding authors.}}
\maketitle
\setlength{\abovedisplayskip}{4pt plus 2pt minus 1pt}
\setlength{\belowdisplayskip}{4pt plus 2pt minus 1pt}

\begin{abstract}
Collaborative assessment of material deterioration in civil infrastructure is an important application of computational social systems. Inspection teams draw on evidence from multiple sites to decide which concrete surfaces warrant closer examination. Each site must screen images before current labels arrive, even as inspection conditions evolve. When sites exchange models infrequently, a small gradient at the network mean during training can mask a large gradient at the model used for screening. This paper formulates concrete crack detection as a decentralized online optimization problem with noisy function-value feedback. To address this problem, we develop VALUE-DFL, in which each site updates a table of component estimates using one-point queries and holds the graph correction fixed between peer exchanges. A Lyapunov analysis separates disagreement at deployment from the subsequent displacement of the network mean. The resulting communication schedule preserves the stationarity rate at deployment achieved by exchanging models after every local update. For $T$ local updates per site and a known upper bound $V=o(T)$ on cumulative objective variation, $O(T^{2/3}(1+V)^{1/3})$ communication rounds suffice to bound the average squared norm of the current global gradient at deployment by $O(((1+V)/T)^{1/3})$. Experiments on three real-world concrete image datasets demonstrate the effectiveness of VALUE-DFL for crack detection.
\end{abstract}

\begin{IEEEkeywords}
Decentralized federated learning, distributed online optimization, computational social systems, zeroth-order feedback, collaborative inspection.
\end{IEEEkeywords}

\section{Introduction}\label{sec:introduction}
\IEEEPARstart{C}{oncrete} cracks can be difficult to distinguish from surface markings under uneven lighting~\cite{vexp_codebrim2019}. Monitoring data from multiple bridges can inform the assessment of individual structures~\cite{cheema2025clustered}, yet each inspection team must decide which images warrant closer review. This interplay between shared evidence and local judgment makes infrastructure inspection a natural application of computational social systems.

\begin{figure}[!t]
    \centering
    \includegraphics[width=\columnwidth]{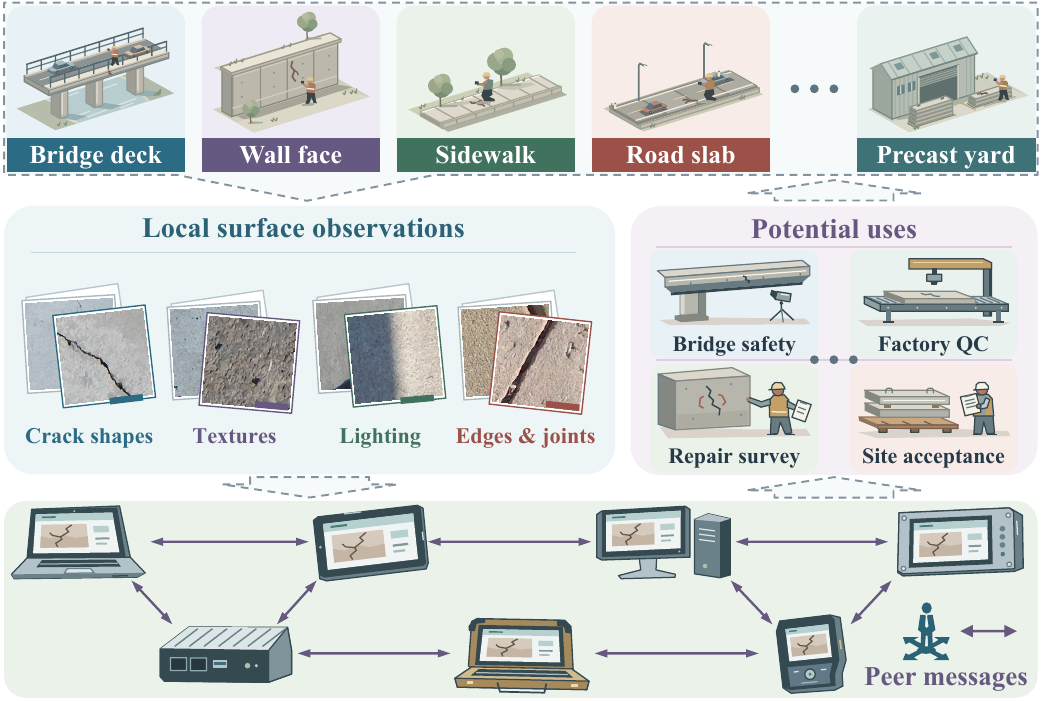}
    \caption{Collaborative crack inspection. Operators score observations locally and exchange model information with neighboring sites.}\label{fig:F1}
\end{figure}

A crack pattern rarely seen by one inspection team may be familiar to another. For example, a pavement inspector could draw on observations from bridge decks even when the prevalence of cracks differs between the two sites. The two teams work on different schedules, and limited bandwidth can make it costly to exchange models after every local update~\cite{singh2025gossip,viswanathan2026fedwan,liu2025compressedfl}. Decentralized federated learning allows each operator to keep its inspection records on site and share model updates directly with selected peers~\cite{li2020federated,zhang2025personalizeddfl}, as illustrated in Fig.~\ref{fig:F1}. Whether a defect confirmed on a bridge informs the next round of pavement screening then depends on when the teams exchange their updates.

How many local updates can sites perform between exchanges as inspection conditions evolve? Distributed optimization relates convergence to the number of local steps~\cite{lian2017,koloskova2020,woodworth2020} and the network topology~\cite{duchi2012}. When a local scoring routine returns only a noisy loss for a given record and model, zeroth-order methods provide stationarity guarantees~\cite{ghadimi2013,hajinezhad2019,mhanna2023} and quantify the cost of estimating a search direction~\cite{liu2020primer}. A difficulty in online inspection is that the model used to select images for review must be deployed before the site can query the loss on newly labeled records. Suppose all sites deploy the same model at the start of a round. Their disagreement is zero, yet successive local updates can move the network mean far from that model. A small gradient at the mean can then coexist with a large gradient at the model used for screening. When sites deploy different models, their initial disagreement introduces a second source of error. Both effects must be measured against the objective in force at deployment, which may change as teams move from one structure to the next.

We study this problem using value-based linearized ADMM with local updates and peer-to-peer exchanges for decentralized federated learning (VALUE-DFL). Each site refreshes its component estimates from one-point queries and holds the graph correction fixed between exchanges. A Lyapunov analysis of the second-order network dynamics separates disagreement at deployment from the displacement of the network mean during local training. This yields a bound on the average squared norm of the current global gradient at the models used for screening. For a fixed budget of local updates, the bound specifies how often sites need to communicate to retain the guarantee as objective variation increases.

\subsection{Related Work}
\paragraph{Decentralized optimization}
Consensus correction and gradient tracking link network mixing to optimization progress~\cite{shi2015,nedic2017,tang2018}. Smooth convex tracking exploits historical gradients~\cite{qu2018}, and stochastic variants quantify steady-state error~\cite{pu2021}. For nonconvex objectives, tracking analyses refine the dependence on network connectivity~\cite{xin2021,koloskova2021gt}, while complexity bounds distinguish communication from stochastic-oracle costs~\cite{lu2021}. Multiple local updates save exchanges but introduce drift~\cite{stich2019,karimireddy2020}. Under heterogeneous data, client agreement and predictive fit provide complementary information~\cite{lin2021qgm,kong2021}. Local-training ADMM~\cite{ren2026} and its derivative-free extension SPADE-DFL~\cite{wei2026spade} freeze a graph correction during local updates. SPADE-DFL bounds the gradient at internal means and the disagreement under a fixed objective. Its nonprivate analysis allows a growing number of local steps. Here the evaluation point is the individual site's pre-query model, and the online objective may vary between deployments. Section~\ref{sec:method} gives the exact relation between the update rules.

\paragraph{Zeroth-order estimation}
Random smoothing connects function values to approximate gradients~\cite{nesterov2017}. Paired evaluations alter both dimension dependence and query cost~\cite{duchi2015zo}. Stochastic approximation and distributed multi-query methods provide nonconvex stationarity guarantees from scalar observations~\cite{ghadimi2013,tang2021zo}. 1P-DSGT-NC uses one noisy value per step to control a weighted average of squared gradients at the network mean~\cite{mhanna2023}, whereas ZONE-M uses two-point estimates within a primal--dual framework~\cite{hajinezhad2019}. DZOVR combines two-point estimation, recursive variance reduction, and gradient tracking~\cite{vexp_dzovr}. DGFM$^{+}$ combines randomized smoothing, SPIDER-type variance reduction, and gradient tracking for Lipschitz nonconvex objectives that may be nonsmooth~\cite{vexp_dgfm}. ZO-MGT uses two-point Rademacher estimates with exponential moving-average momentum and gradient tracking~\cite{vexp_zomgt}. SAGA, nonconvex SVRG, SPIDER and PAGE use reference information to control finite-sum sampling error~\cite{defazio2014,reddi2016,fang2018,li2021}. Zeroth-order reference estimators also incur directional bias~\cite{liu2018zo,ji2019zo}. Coordinate-query methods combine these estimators with gradient tracking~\cite{mu2026zo}. In a one-point method, a stored direction--value product carries the noise of its original query. The usefulness of this reference depends on its covariance with the current conditional component mean. We quantify that dependence separately from the unconditional second moment needed for descent. For spherical directions, ball smoothing gives a sharper bias constant~\cite{flaxman2005}.

\paragraph{Online optimization}
Networked prediction--correction methods track convex objectives~\cite{simonetto2017}, while running primal--dual methods address time-varying nonconvex problems~\cite{tang2022running}. Cooperative zeroth-order methods update joint actions from observed costs~\cite{tang2023feedback}. Function-value variation measures how far an objective can move from one round to the next~\cite{besbes2015}. Roy et al.~\cite{roy2022} study first- and second-order criteria for nonstationary zeroth-order optimization. In online nonconvex optimization, local regret can aggregate gradients over a temporal window~\cite{hazan2017}. Each site deploys its model before querying the current objective. After an abrupt shift, a small gradient on past data can mask a large current gradient. We therefore evaluate each deployed model on the current loss and count all subsequent queries, including memory initialization. Table~\ref{tab:related-methods} compares communication over $T$ local updates per site. For example, 1P-DSGT-NC sends two vectors per directed link at every update. With a bounded variation budget, VALUE-DFL sends one vector every $\Theta(T^{1/3})$ updates. Query costs also depend on batch sizes and memory resets.
\begin{table*}[!t]
\centering
\caption{Communication cost and stationarity criteria for $T$ local updates per site.}\label{tab:related-methods}
\footnotesize
\setlength{\tabcolsep}{2.7pt}
\renewcommand{\arraystretch}{1.13}
\begin{tabular*}{\textwidth}{@{}l@{\extracolsep{\fill}}lclcc@{}}
\toprule
Method & Feedback & Objective & Performance criterion & Vectors/stage & Total stages\\
\midrule
ZONE-M~\cite{hajinezhad2019} & Two-point & Fixed & Primal--dual residual and feasibility & 1 & $T$\\
1P-DSGT-NC~\cite{mhanna2023} & One-point & Fixed & Gradient at the network mean & 2 & $T$\\
ZO-MGT~\cite{vexp_zomgt} & Two-point & Fixed & Gradient at the network mean & 2 & $T$\\
DZOVR~\cite{vexp_dzovr} & Two-point & Fixed & Gradient at the network mean & 1 & $2T$\\
DGFM$^{+}$~\cite{vexp_dgfm} & Two-point & Fixed & Goldstein stationarity & 1 & $\ge 2T$\\
Roy et al.~\cite{roy2022} & One- or two-point & Online & Nonstationary regret & \multicolumn{2}{c}{Centralized}\\
\midrule
LT-ADMM-VR~\cite{ren2026} & Gradients & Fixed & Gradients at mean iterates & 1 & $T/\tau$\\
SPADE-DFL~\cite{wei2026spade} & One-point & Fixed & Internal means and consensus, $O(T^{-1/3})$ & 1 & $\Theta(T^{2/3})$\\
\midrule
\textbf{VALUE-DFL} & One-point & Fixed & Pre-query site models, $O(T^{-1/3})$ & 1 & $\Theta(T^{2/3})$\\
\textbf{VALUE-DFL} & One-point & Online & Pre-query site models, $O((B_K/T)^{1/3})$ & 1 & $\Theta(T^{2/3}B_K^{1/3})$\\
\bottomrule
\end{tabular*} 
\end{table*}

\subsection{Contributions}
The main contributions concern the evaluation point, communication frequency and local query costs.
\begin{itemize}
\item \emph{Stationarity at deployment.} For the local-training recursion of~\cite{ren2026,wei2026spade}, a Lyapunov estimate accommodates distinct initial models and state-dependent inputs. A transfer inequality separates network disagreement from within-round displacement without multiplying the internal stationarity error by the local-step count. With a fixed objective and a fixed number of local steps, the resulting rates are $O(K^{-1/3})$ for deployed stationarity and $O(K^{-1})$ for average disagreement.
\item \emph{Communication in online optimization.} For a supplied variation budget $\overline{\mathcal V}_K$, write $B_K=1+\overline{\mathcal V}_K$. With $T=K\tau$ local updates per site, $\Theta(T^{2/3}B_K^{1/3})$ exchanges suffice for an $O((B_K/T)^{1/3})$ bound at deployment. Horizon-only tuning covers finitely many bounded shifts. Under persistent drift, a separate bound relates the tracking error to long-run average variation.
\item \emph{Allocation of local queries.} An exact sampling identity characterizes when stored one-point observations reduce conditional variance. On three crack image datasets and four partitions per dataset, VALUE-DFL leads the strongest baseline by $0.79$ percentage points in macro-average accuracy at the largest shared payload. In robust regression, reallocating local steps and batch size reduces terminal loss by $23.1\%$ at fixed cost. A separate memory ablation measures the value of spending the table budget on fresh queries.
\end{itemize}

Sections~\ref{sec:problem}--\ref{sec:stationarity} develop the online model, algorithm and analysis. Sections~\ref{sec:applicability} and~\ref{sec:experiments} give an admissible model and experiments. The supplement contains detailed proofs and additional results.

\section{Decentralized Online Optimization}\label{sec:problem}
\subsection{Inspection Network and Feedback Timing}
Throughout, $\norm\cdot$ is the Euclidean norm, $\norm\cdot_2$ is the induced matrix norm, and $\col$ denotes vertical stacking. Unless stated otherwise, $\sum_{k,t}$ ranges over $0\le k<K$ and $0\le t<\tau$.
There are $N\ge2$ clients on a fixed connected undirected graph $\mathcal G=(\mathcal V,\mathcal E)$, with neighbors $\mathcal N_i$ and Laplacian $L_G$. Its eigenvalues satisfy $0=\lambda_1<\lambda_2\le\cdots\le\lambda_N$. The dimension is $d$, the local component counts are $m_i$, and the batch sizes satisfy $1\le b_i\le m_i$. All clients use $\tau\ge1$ local steps per round. Define
\begin{equation}\label{eq:objective}
 f_{i,k}(x)=\frac1{m_i}\sum_{h=1}^{m_i}f_{i,h,k}(x),\quad
 F_k(x)=\frac1N\sum_i f_{i,k}(x).
\end{equation}
Each client represents one inspection operator. A component is one scored record, and an edge is a reciprocal information-sharing relationship. Equation~\eqref{eq:objective} gives equal weight to each site even when record counts differ. The component mix may change between inspection periods while the collaboration graph remains fixed. For fixed components $f_{i,h,k}=f_{i,h}$, the problem reduces to $\min_{x\in\R^d}F(x)$. In the online setting, the sites seek first-order tracking of the sequence $\{F_k\}$. Neither the components nor $F_k$ need be convex.

In round $k$, client $i$ selects $x_{i,k}$ using only its initial state, past local feedback and messages received through round $k-1$. The site deploys this model before observing the current loss. The current finite sum then remains fixed during memory initialization and $\tau$ local steps. Their endpoint becomes $x_{i,k+1}$. Thus $K$ counts deployments and $K\tau$ counts local updates per site. A scalar query returns $\widetilde f_{i,h,k}(y)=f_{i,h,k}(y)+\zeta_{i,h,k}(y)$. Training uses only current component values. Global gradients and losses are reserved for evaluation.

\subsection{Stationarity and Disagreement}
Let $\bx_k=N^{-1}\sum_i x_{i,k}$ and $\bphi_k^t=N^{-1}\sum_i\phi_{i,k}^t$, where $\phi_{i,k}^t$ is the local training state. The primary criterion is
\begin{equation}\label{eq:Sdep}
 \Sdep=\frac1{KN}\sum_{k=0}^{K-1}\sum_i
 \E\norm{\nabla F_k(x_{i,k})}^2.
\end{equation}
The gradient in \eqref{eq:Sdep} is that of the global objective. Individual local gradients may remain nonzero at a global stationary point. For analysis, also set
\begin{align}
 \Sint&=\frac1{K\tau}\sum_{k,t}\E\norm{\nabla F_k(\bphi_k^t)}^2,\notag\\
 \calC_k&=\frac1N\sum_i\E\norm{x_{i,k}-\bx_k}^2,\quad
 \Cavg=\frac1K\sum_k\calC_k.\notag
\end{align}
Small $\Sdep$ and $\Cavg$ express average first-order accuracy and agreement. For a fixed objective, a uniformly sampled recorded client--deployment pair has expected squared gradient $\Sdep$. A zero gradient can also occur at a saddle point or a local maximum. Objective values provide a complementary measure of the attained fit. In the online setting, the index $k$ identifies both the model and its evaluation objective. For example, the first deployment after a target shift is scored on the new target even though its parameters were learned from earlier observations. Thus \eqref{eq:Sdep} measures first-order tracking without requiring a sequence of global minimizers.

\subsection{Assumptions and Objective Variation}
To distinguish changes in inspection conditions from sampling noise, we first specify how the losses evolve.
\begin{assumption}\label{ass:sequence}
The loss sequence is fixed in advance or independent of the learner's random draws.
\end{assumption}
We condition on the realized loss sequence. Uniform deterministic bounds then hold unconditionally as well. Let $\mathcal R$ be a deterministic convex set that almost surely contains all client and mean iterates, including $\bx_K$, the segments joining them, and their perturbation neighborhoods.

\begin{assumption}\label{ass:regularity}
Each $f_{i,h,k}$ is $L$-smooth on $\mathcal R$. For all $x\in\mathcal R$ and $k$, $F_k(x)\ge\underline F>-\infty$.
\end{assumption}
Section~\ref{sec:applicability} gives a nonconvex example with $\mathcal R=\R^d$.

At step $(k,t)$, $\mathcal F_{k,t}$ records the states, past observations and current memory entries before sampling. Write $\mathcal F$ for the history just before a query, updated sequentially during initialization. A fresh component draw consists of a direction and the associated oracle noise.

\begin{assumption}\label{ass:sampling}
Given $\mathcal F_{k,t}$, each batch is uniform without replacement and independent of all fresh component draws, which are mutually independent. Each direction~satisfies
\[
 \E[z\mid\mathcal F]=0,\quad \E[zz^\top\mid\mathcal F]=c_z I_d,\quad
 \norm z\le R_z,\quad c_z>0.
\]
\end{assumption}

We also need to control the noise and magnitude of each observed loss. At $y=x+\mu z$, we suppress the client, component and round indices on $f$, $\widetilde f$ and $\zeta$.
\begin{assumption}\label{ass:oracle}
At every adaptive query, including initialization, each candidate component satisfies
\[
 \E[\zeta(y)\mid\mathcal F,z]=0,\qquad
 \E[|\widetilde f(y)|^2\mid\mathcal F,z]\le M_o^2.
\]
\end{assumption}
By conditional Jensen's inequality, $|f(y)|\le M_o$ at every such query. The bound thus restricts the function values reached by the algorithm as well as the noise. All rate statements use constants uniform in the horizon.

To account for variation across rounds, define
\begin{equation}\label{eq:variation}
 \mathcal V_K=\sum_{k=1}^{K-1}\sup_{x\in\mathcal R}
 |F_k(x)-F_{k-1}(x)|,\quad
 \Delta_K=\Delta_0+\mathcal V_K,
\end{equation}
where $\Delta_0=F_0(\bx_0)-\underline F$. For the finite-time analysis we assume $\mathcal V_K<\infty$, with $\mathcal V_K=0$ for a fixed objective. Corollaries~\ref{cor:dynamic-nc} and~\ref{cor:joint} use an upper bound on $\mathcal V_K$ supplied before training.

\section{Derivative-Free Decentralized Protocol}\label{sec:method}
VALUE-DFL provides a stationarity bound for the models that sites deploy before receiving feedback. For a fixed objective, it matches the convergence rate and communication complexity reported for internal network means in Table~\ref{tab:related-methods}, even when sites start from different models. For time-varying objectives, we show in Corollary~\ref{cor:joint} how to choose the communication interval according to the variation budget while preserving the stationarity rate achieved by communicating after every local update.

\begin{figure*}[!t]
    \centering
    \includegraphics[width=\textwidth]{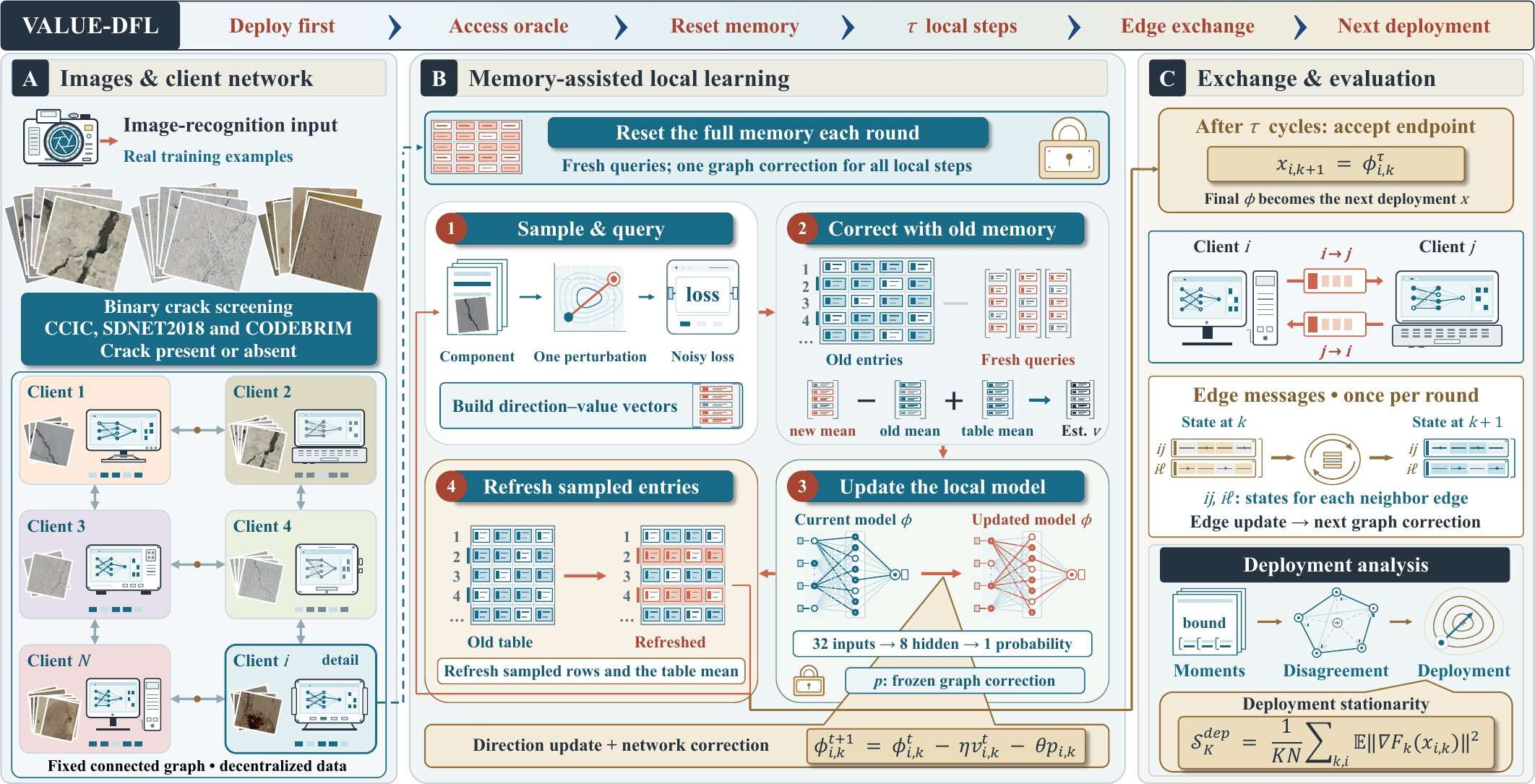}
    \caption{One inspection period. Each site deploys its model before receiving current scores, initializes the component table, and performs $\tau$ local updates with a fixed correction. Each directed edge then carries one vector.}\label{fig:value-dfl-overview}
\end{figure*}

Each site follows the update sequence illustrated in Figure~\ref{fig:value-dfl-overview}. At the start of round $k$, site $i$ deploys $x_{i,k}$ and then initializes its component table using fresh one-point queries of the current loss. During the next $\tau$ local steps, the site updates its model after each query batch while holding the graph correction fixed. At the end of the round, neighboring sites exchange one vector in each direction and update their edge variables.

\subsection{Initialization and Local Updates}
The edge initialization ensures that graph corrections sum to zero even when sites start from different models.
\begin{assumption}\label{ass:params}
The initial models are deterministic, $z_{ij,0}=\rho x_{i,0}$, and $\eta,\mu,\theta,\rho$ are positive constants within a run.
\end{assumption}

The normalized objective step is $\alpha=\eta\mu$, and the roundwise consensus gain is $a=\tau\rho\theta$. The implementation applies $\eta$ to an unnormalized direction--value estimate. The analysis applies $\alpha$ to that estimate divided by $\mu$. Section~\ref{sec:network} characterizes the admissible consensus interval. Setting $\theta=a/(\tau\rho)$ fixes the consensus dynamics as $\eta$ and $\mu$ vary across runs.

At round $k$, site $i$ sets $\phi_{i,k}^0=x_{i,k}$ and computes
\begin{equation}\label{eq:penalty}
 p_{i,k}=\rho|\mathcal N_i|x_{i,k}-\sum_{j\in\mathcal N_i}z_{ij,k}.
\end{equation}
The correction in \eqref{eq:penalty} is computed from the deployed state and held fixed throughout the local stage.

For every component, draw a fresh reference direction and make one initialization query:
\begin{align}
 a_{i,h,k}^0&=\frac1{c_z}z_{i,h,k}^{0,\rm init}
 \widetilde f_{i,h,k}(x_{i,k}+\mu z_{i,h,k}^{0,\rm init}),\label{eq:init-memory}\\
 \bar a_{i,k}^0&=\frac1{m_i}\sum_h a_{i,h,k}^0.\notag
\end{align}
Each entry retains the observation noise in the stored vector. Reuse costs no queries. Every round starts with a fresh table, even if the preceding round used full batches.

At each local step $t$, site $i$ draws a batch $\mathcal B_{i,k}^t$. For each $h\in\mathcal B_{i,k}^t$, a single query yields
\begin{equation}\label{eq:q}
 q_{i,h,k}^t=c_z^{-1}z_{i,h,k}^t
 \widetilde f_{i,h,k}(\phi_{i,k}^t+\mu z_{i,h,k}^t).
\end{equation}
The estimator and state update are
\begin{align}
 v_{i,k}^t&=\frac1{b_i}\sum_{h\in\mathcal B_{i,k}^t}
 (q_{i,h,k}^t-a_{i,h,k}^t)+\bar a_{i,k}^t,\label{eq:v}\\
 \phi_{i,k}^{t+1}&=\phi_{i,k}^t-\eta v_{i,k}^t-\theta p_{i,k}.\label{eq:local}
\end{align}
After computing the difference against the old entries, refresh sampled components
\begin{align}
 a_{i,h,k}^{t+1}&=q_{i,h,k}^t,\quad h\in\mathcal B_{i,k}^t,\label{eq:refresh}\\
 \bar a_{i,k}^{t+1}&=\bar a_{i,k}^{t}+\frac1{m_i}
 \sum_{h\in\mathcal B_{i,k}^t}(q_{i,h,k}^t-a_{i,h,k}^t).\label{eq:mean-refresh}
\end{align}
Unsampled entries are retained. The memory state consists of the numerical entries and their mean.

\subsection{Peer Exchange and Resource Costs}
After $\tau$ local steps, site $i$ sets
\begin{equation}\label{eq:accept}
 x_{i,k+1}=\phi_{i,k}^{\tau}.
\end{equation}
The peer message and edge update are
\begin{align}
 m_{i\to j,k}&=z_{ij,k}-2\rho x_{i,k+1},\label{eq:message}\\
 z_{ij,k+1}&=\tfrac12(z_{ij,k}-m_{j\to i,k})\notag\\
 &=\tfrac12(z_{ij,k}-z_{ji,k}+2\rho x_{j,k+1}).\label{eq:edge}
\end{align}
Algorithm~\ref{alg:value} applies to both fixed objectives and online optimization. The new endpoint is available for the next deployment. No current-round score enters the decision at the start of the same round.

\begin{algorithm}[t]
\caption{VALUE-DFL at inspection site $i$}\label{alg:value}
\small
\begin{algorithmic}[1]
\REQUIRE Assumption~\ref{ass:params} parameters, $K,\tau,m_i,b_i$, direction law.
\FOR{$k=0,\ldots,K-1$}
\STATE Deploy $x_{i,k}$ before current-round observations.
\STATE Access the current component losses at site $i$.
\STATE Set $\phi_{i,k}^0=x_{i,k}$. Compute and freeze $p_{i,k}$ by \eqref{eq:penalty}.
\STATE Use $m_i$ queries to initialize the table and its mean by \eqref{eq:init-memory}.
\FOR{$t=0,\ldots,\tau-1$}
\STATE Draw a batch $\mathcal B_{i,k}^t$ of size $b_i$ uniformly without replacement.%
\STATE Draw fresh directions and form \eqref{eq:q} with one query per selected component.
\STATE Compute $v$ using the old memory in \eqref{eq:v}.
\STATE Update the local state using \eqref{eq:local}.
\STATE Refresh the table and mean by \eqref{eq:refresh}--\eqref{eq:mean-refresh}.
\ENDFOR
\STATE Accept the local endpoint by \eqref{eq:accept}.
\STATE Send \eqref{eq:message} to each neighbor. Receive its message.
\STATE Update every edge variable by \eqref{eq:edge}.
\ENDFOR
\end{algorithmic}
\end{algorithm}

In each round, site $i$ uses $m_i$ queries to initialize its table and $\tau b_i$ for local updates. Summing over sites and rounds gives
\begin{equation}\label{eq:queries}
 Q_K=K\sum_i(m_i+\tau b_i).
\end{equation}
The $2K|\mathcal E|$ directed messages each contain $d$ scalars. At $s$ bytes per scalar the sent payload is $2K|\mathcal E|ds$ bytes. Setup, headers, retransmissions and offline evaluation are excluded. Storing the table and edge states costs $O((m_i+|\mathcal N_i|)d)$ scalars at site $i$. At fixed $K$, increasing $\tau$ without increasing the query budget requires a proportional reduction in $b_i$. At fixed $T=K\tau$, an increase in $\tau$ reduces both the number of exchanges and the number of table initializations. The allocation experiment in Section~\ref{sec:experiments} fixes $K$ and varies $b_i$ with $\tau$.

\subsection{Estimator Bias and Variance}
The local iterate and the stored entries depend on the same past observations. Conditioning on the history before sampling lets us isolate the effect of reusing these entries. For a single query, define
\[
 B_q=R_z^2M_o^2/c_z^2,\qquad B_b=LR_z^3/(2c_z).
\]
For $m_i>1$, let $\gamma_i=(m_i-b_i)/(b_i(m_i-1))$ and set $\gamma_i=0$ for $m_i=1$. This finite-population factor determines the memory contribution to the estimator bound
\begin{equation*}
 B_v=B_q\max_i(1+\sqrt{\gamma_i})^2\le4B_q.
\end{equation*}
For uniform spherical and normalized Rademacher directions, $c_z=1/d$ and $R_z=1$, so $B_q=d^2M_o^2$ and $B_b=Ld/2$. The bound $B_v$ is nonincreasing in the batch sizes and equals $B_q$ for full batches. The following lemma explains why the table cancels from the conditional mean but enters the second-moment bound.

\begin{samepage}
\begin{lemma}\label{lem:estimator}
Each query under Assumptions~\ref{ass:regularity}--\ref{ass:oracle} satisfies
\begin{align*}
 \E[q_{i,h,k}^t\mid\mathcal F_{k,t}]&=\mu\nabla f_{i,h,k}(\phi_{i,k}^t)+\beta_{i,h,k}^t,\\
 \norm{\beta_{i,h,k}^t}&\le B_b\mu^2,\quad
 \E[\norm{q_{i,h,k}^t}^2\mid\mathcal F_{k,t}]\le B_q.
\end{align*}
The control variate satisfies
\begin{align}
 \E[v_{i,k}^t\mid\mathcal F_{k,t}]&=\mu(\nabla f_{i,k}(\phi_{i,k}^t)+b_{i,k}^t),\label{eq:v-mean}\\
 \norm{b_{i,k}^t}&\le B_b\mu,\quad \E\norm{v_{i,k}^t}^2\le B_v.\notag
\end{align}
Furthermore, $\E\norm{a_{i,h,k}^t}^2\le B_q$. The innovation $v_{i,k}^t-\E[v_{i,k}^t\mid\mathcal F_{k,t}]$ has conditional mean zero and unconditional second moment at most $B_v$.
\end{lemma}
\end{samepage}

For a realized table, uniform sampling gives
\begin{equation}\label{eq:memory-cancel}
 \E\left[\frac1{b_i}\sum_{h\in\mathcal B_{i,k}^t}a_{i,h,k}^t
 \middle|\mathcal F_{k,t}\right]=\bar a_{i,k}^t.
\end{equation}
The current iterate depends on past table updates. Once we condition on $\mathcal F_{k,t}$, however, the entries are fixed and \eqref{eq:memory-cancel} cancels their contribution to the mean of $v_{i,k}^t$. To bound the second moment of a stored entry, consider its two possible values at the next step. An unselected entry retains its previous value, whereas a selected entry is replaced by a fresh query. Induction gives the unconditional bound $B_q$. As shown in Supplement~I, the factor $\gamma_i$ in $B_v$ comes from the variance of the sampled table average.

For one client and local step, suppress indices and put
$M_h=\E[q_h\mid\mathcal F]$, $d_h=M_h-a_h$,
$\bar d=m^{-1}\sum_hd_h$, and
$s_h^2=\E[\norm{q_h-M_h}^2\mid\mathcal F]$.
\begin{samepage}
\begin{proposition}[Exact conditional variance]\label{prop:variance}
For a batch of size $b$,
\begin{align}\label{eq:variance}
 &\E\left[\left\|v-\frac1m\sum_hM_h\right\|^2\middle|\mathcal F\right]\notag\\
 &\quad=\frac{m-b}{b(m-1)}\frac1m\sum_h\norm{d_h-\bar d}^2
       +\frac1{bm}\sum_hs_h^2.
\end{align}
For $m=1$, the first term is defined to be zero.
\end{proposition}
\end{samepage}

The first term measures variation in the component means after subtracting the stored entries. The second is fresh-query noise and remains under full sampling. Supplement~I derives both terms by conditioning on the sampled batch.

\begin{remark}\label{rem:criterion}
Let $\gamma=\gamma_i$ and $\operatorname{Var}_h(A)=m^{-1}\sum_h\norm{A_h-\bar A}^2$. Define $\operatorname{Cov}_h(A,B)$ by the analogous centered inner product. Let $\widehat v_{\rm plain}$ average $b$ fresh queries under the same sampling law and pre-step history. For vector estimators, variance denotes the trace of the conditional covariance. Subtracting the plain variance from \eqref{eq:variance} gives
\begin{equation*}
 \operatorname{Var}(v\mid\mathcal F)-
 \operatorname{Var}(\widehat v_{\rm plain}\mid\mathcal F)
 =\gamma\bigl[\operatorname{Var}_h(a)-2\operatorname{Cov}_h(M,a)\bigr].
\end{equation*}
Indeed, the fresh-query term cancels and the sampling term changes from $\gamma\operatorname{Var}_h(M)$ to $\gamma\operatorname{Var}_h(M-a)$. For $b<m$, a strict reduction occurs exactly when $2\operatorname{Cov}_h(M,a)>\operatorname{Var}_h(a)$. A noisy table can fail this test even immediately after initialization. This comparison fixes the fresh batch size. An equal-cost comparison must also count the queries used to reset the table.
\end{remark}

\begin{remark}\label{rem:memory-limit}
Condition on the history before round initialization. At the first local step, suppose the $m$ components have identical query laws at the current point, with mean $M$ and centered second moment $\sigma_q^2$. Let the initialization and fresh queries be independent copies. Averaging over both sources of randomness, Proposition~\ref{prop:variance} yields
\begin{equation*}
 \E\norm{v-M}^2=(\frac{2}{b}-\frac{1}{m})\sigma_q^2,
 \quad \E\norm{\widehat v_{\rm plain}-M}^2=\frac{\sigma_q^2}{b},
\end{equation*}
where $\widehat v_{\rm plain}$ averages $b$ fresh queries. Thus independent initialization adds $(1/b-1/m)\sigma_q^2$ in this homogeneous case. For $b=m$, $v=m^{-1}\sum_hq_h$ pathwise, while initialization still contributes $m$ queries to the round budget. Supplement~I gives the calculation.
\end{remark}

For uniform spherical directions, smoothing over a ball sharpens the bias bound without changing the query rule.

\begin{samepage}
\begin{lemma}[Spherical directions]\label{lem:sphere-bias}
For uniform unit-sphere directions define $f_\mu(x)=\E_{u\sim\mathrm{Unif}(\mathbb B_d)}f(x+\mu u)$. Under the same smoothness and centering conditions,
\begin{equation}\label{eq:sphere-bias}
 \frac{\E[q\mid\mathcal F]}{\mu}=\nabla f_\mu(x),\quad
 \norm{\nabla f_\mu(x)-\nabla f(x)}\le\frac{Ld}{d+1}\mu.
\end{equation}
Thus Lemma~\ref{lem:estimator} and all later bounds may use $B_b=Ld/(d+1)$ for sphere queries, while $B_v$ is unchanged.
\end{lemma}
\end{samepage}

The proof in Supplement~I uses smoothness and the divergence theorem. Both direction laws have $O(\mu)$ bias. The sharper spherical constant enters the same stationarity bound.

\section{Consensus Dynamics and Cumulative Gains}\label{sec:network}
The graph correction controls disagreement but leaves the network mean to the objective updates. We obtain the mean and disagreement dynamics directly from the edge updates.

\subsection{Edge Invariant and Exact State System}
Write $X_k=\col_i(x_{i,k})$, $\mathbf p_k=\col_i(p_{i,k})$,
$\mathsf L=L_G\otimes I_d$, and
$\Pi=(I_N-\mathbf1\mathbf1^\top/N)\otimes I_d$.
The projection $\Pi$ isolates disagreement. To see why the correction leaves the network mean unchanged, consider the sum of the two variables on each edge.
\begin{samepage}
\begin{lemma}\label{lem:edge}
The specified initialization and \eqref{eq:edge} imply
\begin{equation*}
 z_{ij,k}+z_{ji,k}=\rho(x_{i,k}+x_{j,k}),\quad
 \sum_i p_{i,k}=0,\quad \mathbf p_0=0.
\end{equation*}
The penalty and model therefore evolve as
\begin{align}
 \mathbf p_{k+1}&=\mathbf p_k+\rho\mathsf L X_{k+1}-\tfrac\rho2\mathsf L X_k,\label{eq:penalty-recursion}\\
 X_{k+1}&=X_k-\eta V_k-\tau\theta \mathbf p_k,\quad
 V_k=\col_i\Big(\sum_{t=0}^{\tau-1}v_{i,k}^t\Big).\label{eq:x-recursion}
\end{align}
\end{lemma}
\end{samepage}
Set $E_k=\Pi X_k$, $U_k=\mathbf p_k/\rho$, and $D_k=\col(E_k,U_k)$. Both components belong to $\operatorname{range}(\Pi)$. The exact system is
\begin{align}
 D_{k+1}&=AD_k+BW_k,\qquad W_k=-\eta\Pi V_k,\label{eq:system}\\
 A&=\begin{bmatrix}I&-aI\\\mathsf L/2&I-a\mathsf L\end{bmatrix},
 \quad B=\begin{bmatrix}I\\\mathsf L\end{bmatrix}.\notag
\end{align}
The zero graph mode describes the mean and is excluded from the stability claim. Restricting \eqref{eq:system} to the product disagreement subspace gives $A_\perp$ and $B_\perp$. Whenever restricted matrices or $H_A$ are used, states and inputs are represented in the corresponding orthonormal disagreement coordinates.

\subsection{Modal Stability and the Lyapunov Metric}
For a nonzero graph eigenvalue $\lambda$, the homogeneous mode and its characteristic polynomial are
\begin{align}
 A_\lambda&=\begin{bmatrix}1&-a\\\lambda/2&1-a\lambda\end{bmatrix},\notag\\
 \det(rI-A_\lambda)&=r^2-(2-a\lambda)r+1-a\lambda/2.\label{eq:poly}
\end{align}
For stable modes, let $H_\lambda$ solve
\begin{equation}\label{eq:lyapunov}
 A_\lambda^\top H_\lambda A_\lambda-H_\lambda=-I_2.
\end{equation}
Supplement~II gives its entries. Assembling the modal solutions in orthonormal disagreement coordinates gives $H_A$. Define
\begin{align}
 \calC_k&=N^{-1}\E\norm{E_k}^2,\quad
 \calP_k=N^{-1}\E\norm{\mathbf p_k}^2,\notag\\
 \calD_0&=N^{-1}\norm{D_0}_{H_A}^2,\quad
 \norm v_{H_A}^2=v^\top H_Av,\notag\\
 h_-&=\lambda_{\min}(H_A),\quad h_+=\lambda_{\max}(H_A),\notag\\
 r_H&=\sqrt{1-h_+^{-1}},\quad b_H=\norm{H_A^{1/2}B_\perp}_2.\notag
\end{align}
The modal polynomial determines the stable range of $a$. Within this range, the Lyapunov metric bounds the cumulative disagreement induced by local updates. Supplement~II gives the constant $C_\perp$.

\begin{samepage}
\begin{theorem}[Consensus stability]\label{thm:network}
Under the fixed connected undirected graph and Assumption~\ref{ass:params}, the homogeneous system \eqref{eq:system} restricted to disagreement is Schur stable if and only if
\begin{equation}\label{eq:stable-range}
 0<a<\frac{8}{3\lambda_N}.
\end{equation}
In this interval, $H_A\succeq I$ and $r_H<1$. If the estimator conditions in Lemma~\ref{lem:estimator} also hold, then
\begin{align}
 \E\norm{W_k}^2&\le N\tau^2\eta^2B_v,\notag\\
 \sum_{k=0}^{K-1}(\calC_k+\calP_k)&\le C_\perp(\calD_0+K\tau^2\eta^2B_v).\label{eq:energy-bound}
\end{align}
The cumulative root-mean-square bounds are
\begin{equation}\label{eq:root-bound}
 \sum_k\sqrt{\calC_k}\le\Gamma_K,\quad
 \sum_k\sqrt{\calP_k}\le\rho\Gamma_K,
\end{equation}
where the common bound is
\begin{equation*}
 \Gamma_K=\frac{\sqrt{\calD_0}+Kb_H\tau\eta\sqrt{B_v}}
 {\sqrt{h_-}(1-r_H)}.
\end{equation*}
\end{theorem}
\end{samepage}
\begin{IEEEproof}[Proof outline]
The second-order Jury inequalities for \eqref{eq:poly} give $0<a\lambda<8/3$ for every nonzero mode, as in~\cite{wei2026spade}. For each stable mode the positive definite solution of \eqref{eq:lyapunov} has the explicit form in Supplement~II, Eq.~(S1). The quadratic identity and Young's inequality bound the state--input cross term pathwise, giving \eqref{eq:energy-bound}. Minkowski's inequality in the mean-square $H_A$ norm bounds the next norm by $r_H$ times the current norm plus $b_H\tau\eta\sqrt{B_v}$. Summing the resulting geometric series yields \eqref{eq:root-bound}. Supplement~II derives the constant $C_\perp$ in~(S2).
\end{IEEEproof}

The squared-energy estimate \eqref{eq:energy-bound} supplies the network term in the nonconvex descent analysis. The auxiliary root estimate separates a horizon-independent initial transient from the accumulated input. Both follow from pathwise inequalities and remain valid for state-dependent inputs.

\subsection{Implications for Separate Consensus Tuning}
To keep the input gains uniform under \eqref{eq:stable-range}, fix the graph, $\rho$, and a strict interior $a$, and set $\theta=a/(\tau\rho)$. Shrinking $\eta$ and $\mu$ then changes the objective input without changing the homogeneous disagreement system. The constants quantify the gain from objective inputs to disagreement and can grow near the stability endpoints or as connectivity weakens. The mean mode is governed separately by \eqref{eq:mean}.

A conservative setting does not require the exact spectrum. If a common bound $\Lambda\ge\lambda_N$ is available, choose $a=\kappa/\Lambda$ with fixed $0<\kappa<8/3$. For maximum graph degree $\Delta_G$, the edge-energy inequality $y^\top L_Gy\le2\Delta_G\norm y^2$ permits $\Lambda=2\Delta_G$. For example, $a=1/(2\Delta_G)$ is strictly stable. The common bound is supplied during network setup. Within the stable interval, $C_\perp$ quantifies the effect of the chosen gain on the finite-time stationarity estimate.

\section{From Consensus to Nonconvex Stationarity}\label{sec:stationarity}
Descent along the network mean describes progress during training. The criterion in \eqref{eq:Sdep}, however, concerns the models deployed before training begins in each round. We relate the two by bounding the distance from each deployed model to the mean at every local step.

\subsection{A Finite-Time Bound at Deployment}
Let $\bv_k^t=N^{-1}\sum_i v_{i,k}^t$. The zero-sum graph correction gives the exact mean recursion
\begin{equation}\label{eq:mean}
 \bphi_k^{t+1}=\bphi_k^t-\eta\bv_k^t,\qquad
 \bphi_k^0=\bx_k,\quad\bphi_k^\tau=\bx_{k+1}.
\end{equation}
Jensen's inequality gives $\E\norm{\bv_k^t}^2\le B_v$ without cross-client independence. We need to control both the dispersion $S_{k,t}=N^{-1}\sum_i\norm{\phi_{i,k}^t-\bphi_k^t}^2$ and the displacement of the mean from $\bx_k$. Set $s_2=(\tau-1)(2\tau-1)/6$.
\begin{samepage}
\begin{lemma}\label{lem:drift}
Lemma~\ref{lem:estimator} and the local recursion give
\begin{align}
 \E S_{k,t}&\le3\calC_k+3t^2\eta^2B_v+3t^2\theta^2\calP_k,\label{eq:drift-square}\\
 \E\norm{\bphi_k^t-\bx_k}^2&\le t^2\eta^2B_v.\notag
\end{align}
Averaging over the local steps yields
\begin{equation}\label{eq:deployment-transfer}
 \Sdep\le2\Sint+2L^2\Cavg+2L^2s_2\eta^2B_v.
\end{equation}
\end{lemma}
\end{samepage}
The transfer follows from the exact identity
\begin{equation*}
 \frac1N\sum_i\norm{x_{i,k}-\bphi_k^t}^2
 =\frac1N\norm{E_k}^2+\norm{\bx_k-\bphi_k^t}^2 .
\end{equation*}
The cross term vanishes because the client deviations from $\bx_k$ sum to zero. The first term measures disagreement at deployment. The second measures how far the mean moves before local step $t$. Keeping only $t=0$ in the definition of $\Sint$ would give $2\tau\Sint+2L^2\Cavg$. Averaging over all $\tau$ steps removes that factor of $\tau$ in \eqref{eq:deployment-transfer} at the cost of the displacement term, which vanishes for $\tau=1$. See Supplement~III for the full argument.

Combining \eqref{eq:deployment-transfer} with descent along \eqref{eq:mean} and the network bound in Theorem~\ref{thm:network} yields a guarantee for the original, unsmoothed objective. Let $\Pavg=K^{-1}\sum_k\calP_k$ and $C_{\rm dep}=\max\{14L^2,12L^2s_2\theta^2\}$.
\begin{samepage}
\begin{theorem}[Stationarity at deployment]\label{thm:stationarity}
Under Assumptions~\ref{ass:sequence}--\ref{ass:params}, a finite variation budget \eqref{eq:variation}, and the strict stability condition \eqref{eq:stable-range}, the protocol satisfies
\begin{align}\label{eq:internal-bound}
 \Sint\le{}&\frac{2\Delta_K}{K\tau\alpha}+2B_b^2\mu^2
 +\frac{L\alpha B_v}{\mu^2}+6L^2s_2\eta^2B_v\notag\\
 &+6L^2\Cavg+6L^2s_2\theta^2\Pavg.
\end{align}
In particular, the deployed-state criterion obeys
\begin{align}\label{eq:main-nc-bound}
 \Sdep\le{}&\frac{4\Delta_K}{K\tau\alpha}+4B_b^2\mu^2
 +\frac{2L\alpha B_v}{\mu^2}+14L^2s_2\eta^2B_v\notag\\
 &+C_{\rm dep}C_\perp
 \left(\frac{\calD_0}{K}+\tau^2\eta^2B_v\right).
\end{align}
The same run also satisfies
\begin{equation}\label{eq:average-consensus}
 \Cavg+\Pavg\le C_\perp
 \left(\frac{\calD_0}{K}+\tau^2\eta^2B_v\right).
\end{equation}
\end{theorem}
\end{samepage}

Equation~\eqref{eq:main-nc-bound} averages over $x_{i,0},\ldots,x_{i,K-1}$. The endpoint $x_{i,K}$ lies outside this time average. The first term combines the initial objective gap and the cost of online variation. The next two terms quantify directional bias and the second moment of the one-point estimator. In particular, $\alpha B_v/\mu^2$ depends on the absolute function-value level as well as observation noise. Lemma~\ref{lem:estimator} makes its batch dependence explicit. The remaining terms account for local displacement and network energy.

\begin{IEEEproof}[Proof outline]
Put $y=\bphi_k^t$, $g=\nabla F_k(y)$, and
$e=N^{-1}\sum_i\nabla f_{i,k}(\phi_{i,k}^t)-g+N^{-1}\sum_i b_{i,k}^t$.
Smoothness gives $\norm e^2\le2L^2S_{k,t}+2B_b^2\mu^2$. Applying the descent lemma to \eqref{eq:mean}, then taking expectations, yields
\begin{align}\label{eq:one-step-descent}
 \E[F_k(\bphi_k^{t+1})-F_k(y)]
 &\le-\tfrac\alpha2\E\norm g^2+\alpha L^2\E S_{k,t}\notag\\
 &\quad+\alpha B_b^2\mu^2+\tfrac L2\eta^2B_v.
\end{align}
Within each round the objective decreases telescope because $\bphi_k^\tau=\bx_{k+1}$. At a round boundary the difference $F_k(\bx_k)-F_{k-1}(\bx_k)$ is bounded above by the corresponding summand of $\mathcal V_K$. The terminal objective is bounded below by $\underline F$. Substituting \eqref{eq:drift-square} gives \eqref{eq:internal-bound}, and \eqref{eq:deployment-transfer} yields the coefficients $14L^2$ and $12L^2s_2\theta^2$ for $\Cavg$ and $\Pavg$. Theorem~\ref{thm:network} then proves \eqref{eq:main-nc-bound} and \eqref{eq:average-consensus}. Supplement~III derives these coefficients explicitly.
\end{IEEEproof}
The bound holds for any positive $\eta$ and $\mu$ satisfying the stated moment conditions.

\subsection{Rates for Fixed and Online Objectives}
For fixed $F$, we choose $\eta$ and $\mu$ to balance the terms in \eqref{eq:main-nc-bound} due to the initial gap, estimator bias and second moment. Fix the graph, $\tau$, $\rho$ and an interior gain $a$ in \eqref{eq:stable-range}, with $\theta=a/(\tau\rho)$. Assume $L$, $M_o$, the direction constants, $\Delta_0$ and $\calD_0$ are bounded uniformly in $K$. Then, initial models may differ.
\begin{samepage}
\begin{corollary}\label{cor:static-nc}
For fixed $F$, choose $\eta_0,\mu_0>0$ and set
\begin{equation}\label{eq:static-tuning}
 \eta=\eta_0K^{-1/2},\quad\mu=\mu_0K^{-1/6},\quad\alpha=\eta_0\mu_0K^{-2/3}.
\end{equation}
Theorem~\ref{thm:stationarity} and the uniform bounds above yield
\begin{equation}\label{eq:static-rates}
 \Sdep=O(K^{-1/3}),\quad \Cavg=O(K^{-1}).
\end{equation}
\end{corollary}
\end{samepage}

The tuning balances $1/(K\alpha)$, $\mu^2$ and $\alpha/\mu^2$. The network and displacement terms are $O(K^{-1})$ for fixed $\tau$. Both direction laws have these exponents. The constants retain the dimension, network, noise and batch dependence of Theorem~\ref{thm:stationarity}. Supplement~III gives the substitution.

If the requested accuracy is $\E\norm{\nabla F(x)}^2\le\epsilon$, uniform client--deployment sampling and \eqref{eq:static-rates} give $K=O(\epsilon^{-3})$ and $Q_K=O(\epsilon^{-3}\sum_i(m_i+\tau b_i))$ with other quantities fixed. For the convention $\E\norm{\nabla F(x)}\le\epsilon$, Jensen's inequality instead gives the sufficient order $K=O(\epsilon^{-6})$. Both query counts include roundwise memory initialization.
For online objectives, cumulative variation enters \eqref{eq:main-nc-bound} through $\Delta_K=\Delta_0+\mathcal V_K$. A bound on $\mathcal V_K$ thus lets us tune $\eta$ and $\mu$ before training.
\begin{samepage}
\begin{corollary}[Known variation budget]\label{cor:dynamic-nc}
Let a finite $\overline{\mathcal V}_K\ge\mathcal V_K$ be supplied before the run, and put $r_K=(1+\overline{\mathcal V}_K)/K$. Under the same uniform conditions, use
\begin{equation*}
 \eta=\eta_0r_K^{1/2},\quad\mu=\mu_0r_K^{1/6},\quad\alpha=\eta_0\mu_0r_K^{2/3}.
\end{equation*}
The resulting bounds are
\begin{equation}\label{eq:dynamic-rates}
 \Sdep=O(r_K^{1/3}+r_K+K^{-1}),\quad
 \Cavg=O(K^{-1}+r_K).
\end{equation}
When $r_K\le1$, the first bound reduces to $O(r_K^{1/3})$. Hence $\overline{\mathcal V}_K=o(K)$ gives vanishing average stationarity and disagreement.
\end{corollary}
\end{samepage}

All parameters are fixed at the start of the run using the supplied budget. The horizon-only choice \eqref{eq:static-tuning} instead gives
\begin{equation}\label{eq:blind-rate}
 \Sdep=O((1+\mathcal V_K)K^{-1/3}+K^{-1}).
\end{equation}
That upper bound vanishes under the stronger condition $\mathcal V_K=o(K^{1/3})$. In particular, a finite number of bounded changes is covered without revealing their occurrence times to the learner. Supplement~III proves both statements.
If variation grows linearly with $K$, the bound need not vanish. We therefore examine the long-run error for fixed stepsizes.
\begin{samepage}
\begin{corollary}\label{cor:tracking}
Suppose the assumptions hold uniformly for an infinite sequence, fix positive $\eta,\mu,\theta,\rho$ with \eqref{eq:stable-range}, and let $\limsup_{K\to\infty}\mathcal V_K/K\le v$. The long-run error satisfies
\begin{align}\label{eq:tracking-bound}
 \limsup_{K\to\infty}\Sdep\le{}&\frac{4v}{\tau\alpha}+4B_b^2\mu^2
 +\frac{2L\alpha B_v}{\mu^2}\notag\\
 &+(14L^2s_2+C_{\rm dep}C_\perp\tau^2)\eta^2B_v.
\end{align}
\end{corollary}
\end{samepage}

The right-hand side is an upper bound on the long-run average first-order error. Its variation term scales as $v/\alpha$, whereas the smoothing and second-moment terms scale as $\mu^2$ and $\alpha/\mu^2$. These opposing dependencies determine a useful constant-parameter balance. Table~\ref{tab:rate-map} summarizes the rates for fixed $\tau$.
\begin{table}[t]
\centering
\caption{Stationarity guarantees at fixed graph and local-step count.}\label{tab:rate-map}
\footnotesize
\setlength{\tabcolsep}{2.2pt}
\renewcommand{\arraystretch}{1.18}
\begin{tabular*}{\columnwidth}{@{}l@{\extracolsep{\fill}}cl@{}}
\toprule
Regime & Bound on $\Sdep$ & Condition\\
\midrule
Fixed objective & $O(K^{-1/3})$ & Known horizon\\
Known budget & $O(r_K^{1/3})$ & $r_K\le1$\\
Horizon only & $O((1+\mathcal V_K)K^{-1/3})$ & $\mathcal V_K=o(K^{1/3})$\\
Persistent drift & Eq.~\eqref{eq:tracking-bound} & Fixed parameters\\
\bottomrule
\end{tabular*}\par\smallskip
\end{table}

\subsection{Communication Complexity}
For a fixed budget of $T=K\tau$ local updates per site, increasing $\tau$ reduces the number of exchanges. The terms $s_2\eta^2$ and $\tau^2\eta^2$ in \eqref{eq:main-nc-bound} determine how far apart these exchanges can be without degrading the stationarity rate.
\begin{samepage}
\begin{corollary}[Communication complexity]\label{cor:joint}
Let $T=K\tau$ count local updates per site and let $B_K=1+\overline{\mathcal V}_K$ for a bound supplied before training. Assume the conditions of Theorem~\ref{thm:stationarity} hold uniformly over the runs, including uniform bounds on $\Delta_0$, $\calD_0$, $B_b$ and $B_v$. Keep the graph, $\rho$ and an interior gain $a$ fixed. Set $\theta=a/(\tau\rho)$ and $u=B_K/T$. With $\eta=\eta_0u^{1/2}$ and $\mu=\mu_0u^{1/6}$ for fixed positive constants,
\begin{equation}\label{eq:joint}
 \Sdep=O\bigl(u^{1/3}+\tau^2u+K^{-1}\bigr).
\end{equation}
For $B_K=O(T)$, choosing $\tau=O((T/B_K)^{1/3})$ preserves the order $O((B_K/T)^{1/3})$. This bound vanishes if $B_K=o(T)$. At $\tau=\Theta((T/B_K)^{1/3})$, the number of exchanges is $K=\Theta(T^{2/3}B_K^{1/3})$.
\end{corollary}
\end{samepage}
\begin{IEEEproof}
Since $s_2\le\tau^2/3$, $s_2\theta^2\le a^2/(3\rho^2)$ and $C_{\rm dep}$ is uniformly bounded. The first three terms of \eqref{eq:main-nc-bound} are $O(u^{1/3})$ because $\Delta_K=O(B_K)$ and $\alpha=\eta_0\mu_0u^{2/3}$. The remaining terms are $O(\tau^2u+K^{-1})$, and $K^{-1}=\tau/T\le\tau^2u$. Substitution gives the stated range.
\end{IEEEproof}

For $B_K=1$, the communication exponent matches that of SPADE-DFL~\cite{wei2026spade}. Assume a common variation budget holds for both schedules below. To achieve $\Sdep\le\epsilon$, choose $T=\Theta(B_K\epsilon^{-3})$ with a sufficiently large constant. At $\tau=1$ this takes $\Theta(B_K\epsilon^{-3})$ stages. Setting $\tau=\Theta(\epsilon^{-1})$ gives
\[
 K=O(B_K\epsilon^{-2}),\quad
 Km_i+Tb_i=O\bigl(B_K(m_i\epsilon^{-2}+b_i\epsilon^{-3})\bigr).
\]
Both the stage count and the number of memory resets fall by a factor of order $\epsilon^{-1}$. The $Tb_i$ fresh queries remain. These bounds are sufficient for the stated tolerance.

\section{A Globally Admissible Nonconvex Model}\label{sec:applicability}
A bounded robust loss~\cite{holland1977} provides a nonconvex model for which the assumptions hold globally. For fixed feature vectors $a_{i,h}\in\R^d$, changing labels $y_{i,h,k}$, and a fixed scale $s>0$, set
\begin{equation}\label{eq:robust-loss}
 f_{i,h,k}(x)=1-\exp\!\left(-\frac{(a_{i,h}^\top x-y_{i,h,k})^2}{2s^2}\right).
\end{equation}
The loss saturates at large residuals and has a scale independent of the round and horizon.

\begin{samepage}
\begin{proposition}\label{prop:admissible-class}
Suppose $\norm{a_{i,h}}\le A$ and the observation noise is conditionally centered with conditional variance at most $\sigma_o^2$. For \eqref{eq:robust-loss}, Assumptions~\ref{ass:regularity} and~\ref{ass:oracle} hold on $\R^d$ with
\begin{equation*}
 L=A^2/s^2,\qquad\underline F=0,\qquad M_o^2=1+\sigma_o^2.
\end{equation*}
For nonzero features the component loss is nonconvex, with negative curvature when $|a_{i,h}^\top x-y_{i,h,k}|>s$. Moreover,
\begin{equation}\label{eq:robust-variation}
 \mathcal V_K\le\frac1{Ns\sqrt{\mathrm e}}\sum_{k=1}^{K-1}\sum_i
 \frac1{m_i}\sum_h|y_{i,h,k}-y_{i,h,k-1}|.
\end{equation}
These properties are uniform over all possible model states and all horizons. Gaussian observation noise with variance $\sigma_o^2$ is allowed.
\end{proposition}
\end{samepage}

Supplement~IV proves the Hessian and label-variation bounds. They hold for every $x\in\R^d$, including adaptively chosen query points. With fixed initialization, $\Delta_0\le1$ and $\calD_0$ is constant, so the prescribed-horizon family meets the uniformity conditions of Corollary~\ref{cor:static-nc}. For online optimization, \eqref{eq:robust-variation} translates total label variation into a budget for Corollaries~\ref{cor:dynamic-nc} and~\ref{cor:joint}. In particular, each abrupt shift contributes at most one to $\mathcal V_K$ because the loss is bounded in $[0,1)$.

For a large residual the gradient tends to zero while the loss approaches one. We therefore evaluate deployed loss alongside the squared gradient in the paired tracking experiment.

\section{Numerical Experiments}\label{sec:experiments}
The image experiments compare predictive performance at equal numbers of communication stages and at equal transmitted volumes. The regression experiments use the loss in \eqref{eq:robust-loss}, which satisfies Proposition~\ref{prop:admissible-class} globally. They examine stationarity under a fixed objective, online tracking under abrupt shifts, and the allocation of local work under fixed query and communication budgets. Supplement~V gives the resource calculations and the independent paired study.

\subsection{Experimental Setup}\label{sec:exp-data}
\begin{figure}[!t]
    \centering
    \includegraphics[width=\columnwidth]{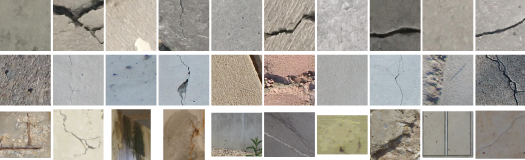}
    \caption{Training images from CCIC (top), SDNET2018 (middle), and CODEBRIM (bottom).}
    \label{fig:dataset-samples}
\end{figure}
\begin{figure*}[!t]
	\centering
        \begin{minipage}[t]{.246\textwidth}
		\centering
		\includegraphics[width=\linewidth]{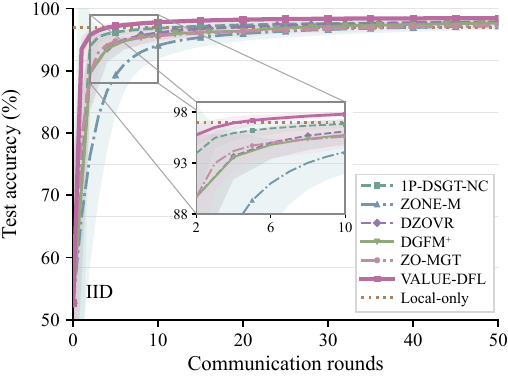}
	\end{minipage}\hfill
        \begin{minipage}[t]{.246\textwidth}
		\centering
		\includegraphics[width=\linewidth]{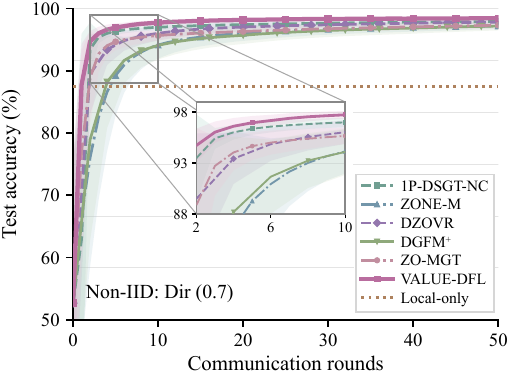}
	\end{minipage}\hfill
        \begin{minipage}[t]{.246\textwidth}
		\centering
		\includegraphics[width=\linewidth]{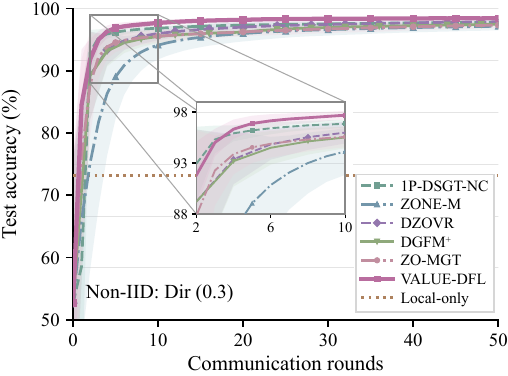}
	\end{minipage}\hfill
        \begin{minipage}[t]{.246\textwidth}
		\centering
		\includegraphics[width=\linewidth]{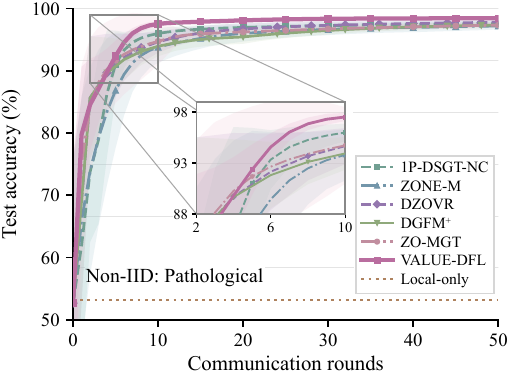}
        \end{minipage}
    \caption{CCIC test accuracy over 50 stages. From left to right, the panels show IID, Dirichlet $0.7$, Dirichlet $0.3$ and pathological partitions.}\label{fig:CCIC}
	\vspace{6pt}

        \begin{minipage}[t]{.246\textwidth}
		\centering
		\includegraphics[width=\linewidth]{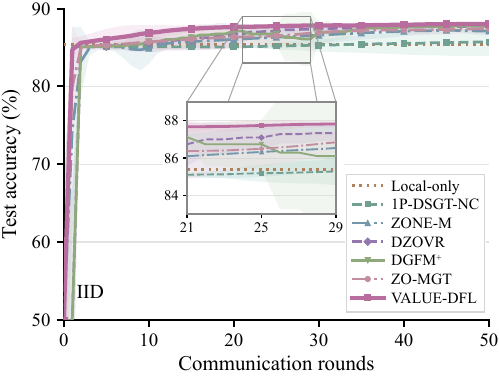}
	\end{minipage}\hfill
        \begin{minipage}[t]{.246\textwidth}
		\centering
		\includegraphics[width=\linewidth]{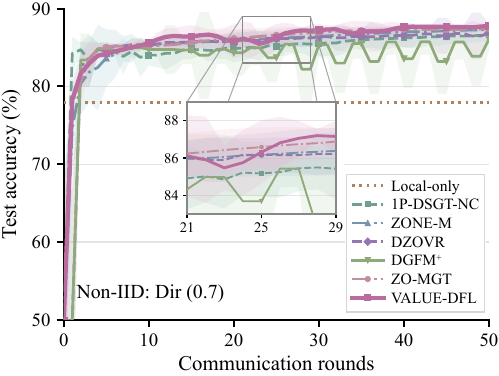}
	\end{minipage}\hfill
        \begin{minipage}[t]{.246\textwidth}
		\centering
		\includegraphics[width=\linewidth]{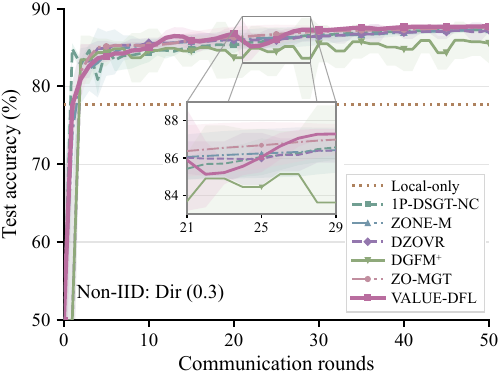}
	\end{minipage}\hfill
        \begin{minipage}[t]{.246\textwidth}
		\centering
		\includegraphics[width=\linewidth]{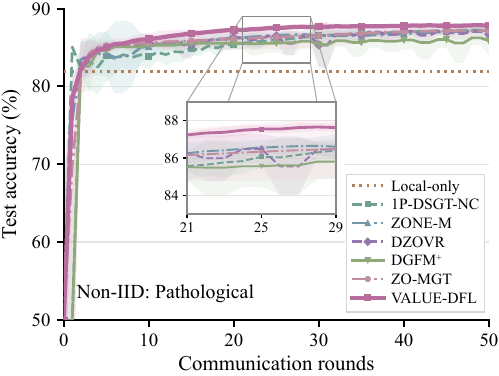}
        \end{minipage}
    \caption{SDNET2018 test accuracy in the same partition order. The insets enlarge the interval around stage 25.}\label{fig:SDNET2018}
	\vspace{6pt}

        \begin{minipage}[t]{.246\textwidth}
		\centering
		\includegraphics[width=\linewidth]{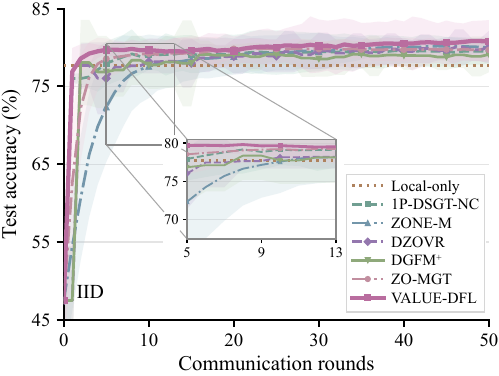}
	\end{minipage}\hfill
        \begin{minipage}[t]{.246\textwidth}
		\centering
		\includegraphics[width=\linewidth]{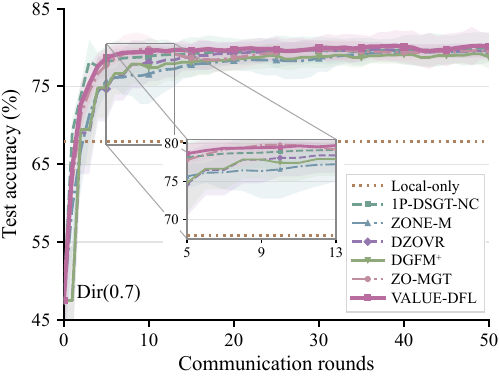}
	\end{minipage}\hfill
        \begin{minipage}[t]{.246\textwidth}
		\centering
		\includegraphics[width=\linewidth]{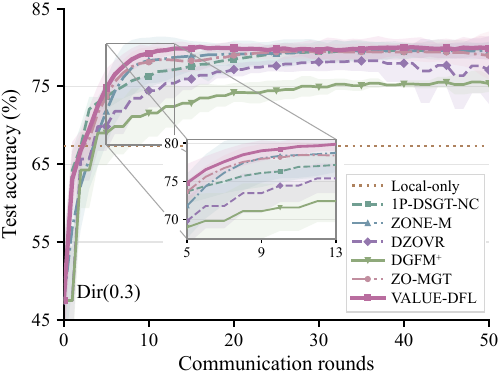}
	\end{minipage}\hfill
        \begin{minipage}[t]{.246\textwidth}
		\centering
		\includegraphics[width=\linewidth]{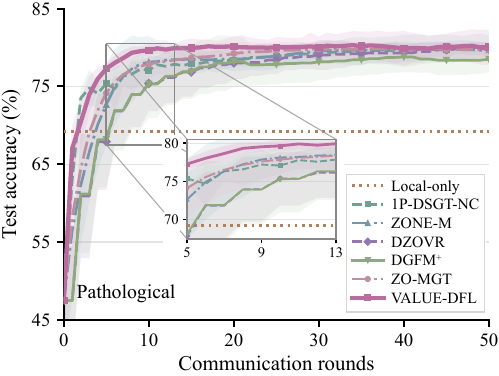}
        \end{minipage}
    \caption{CODEBRIM test accuracy in the same partition order. The insets show early training. Horizontal lines in Figs.~\ref{fig:CCIC}--\ref{fig:CODEBRIM} mark the local-only endpoint.}\label{fig:CODEBRIM}
\end{figure*}
\begin{table*}[!t]
\centering
\caption{Test accuracy (\%) after 50 communication stages across the twelve dataset--partition pairs.}\label{tab:exp-accuracy}
\footnotesize
\setlength{\tabcolsep}{3.1pt}
\renewcommand{\arraystretch}{1.17}
\resizebox{\textwidth}{!}{%
\begin{tabular}{@{}ll*{8}{c}@{}}
\toprule
Dataset & Partition & Local-only & 1P-DSGT-NC & ZONE-M & DZOVR & DGFM$^{+}$ & ZO-MGT & \textbf{VALUE-DFL} & $\Delta_{\mathrm{best}}$ \\
\midrule
CCIC & IID & $96.98 \pm 0.30$ & $\underline{97.85 \pm 0.29}$ & $97.20 \pm 0.58$ & $97.84 \pm 0.34$ & $97.66 \pm 0.39$ & $97.31 \pm 0.49$ & $\mathbf{98.45 \pm 0.09}$ & $+0.60$ \\
 & Dir.\ $0.7$ & $87.43 \pm 4.05$ & $\underline{97.92 \pm 0.30}$ & $97.21 \pm 0.51$ & $97.82 \pm 0.32$ & $97.19 \pm 0.71$ & $97.33 \pm 0.53$ & $\mathbf{98.43 \pm 0.10}$ & $+0.51$ \\
 & Dir.\ $0.3$ & $73.15 \pm 9.26$ & $97.81 \pm 0.26$ & $97.15 \pm 0.65$ & $\underline{97.87 \pm 0.35}$ & $97.47 \pm 0.28$ & $97.33 \pm 0.49$ & $\mathbf{98.43 \pm 0.06}$ & $+0.56$ \\
 & Pathological & $53.19 \pm 6.25$ & $97.57 \pm 0.44$ & $97.20 \pm 0.57$ & $\underline{97.80 \pm 0.39}$ & $97.36 \pm 0.44$ & $97.33 \pm 0.46$ & $\mathbf{98.44 \pm 0.08}$ & $+0.64$ \\
\midrule
SDNET2018 & IID & $85.39 \pm 0.40$ & $85.71 \pm 1.80$ & $87.12 \pm 0.50$ & $87.72 \pm 0.28$ & $\underline{87.73 \pm 0.21}$ & $87.41 \pm 0.56$ & $\mathbf{88.03 \pm 0.10}$ & $+0.30$ \\
 & Dir.\ $0.7$ & $77.95 \pm 0.24$ & $86.64 \pm 0.82$ & $87.30 \pm 0.23$ & $86.86 \pm 1.07$ & $86.05 \pm 1.41$ & $\underline{87.40 \pm 0.42}$ & $\mathbf{87.76 \pm 0.21}$ & $+0.36$ \\
 & Dir.\ $0.3$ & $77.70 \pm 0.23$ & $87.29 \pm 0.33$ & $87.29 \pm 0.22$ & $87.27 \pm 0.29$ & $85.55 \pm 2.58$ & $\underline{87.58 \pm 0.37}$ & $\mathbf{87.73 \pm 0.19}$ & $+0.15$ \\
 & Pathological & $81.95 \pm 0.26$ & $\underline{87.29 \pm 0.25}$ & $87.13 \pm 0.39$ & $86.71 \pm 0.69$ & $85.86 \pm 1.89$ & $87.15 \pm 0.27$ & $\mathbf{87.81 \pm 0.32}$ & $+0.53$ \\
\midrule
CODEBRIM & IID & $77.72 \pm 0.52$ & $79.50 \pm 1.53$ & $79.98 \pm 1.20$ & $\underline{80.01 \pm 2.13}$ & $79.11 \pm 2.28$ & $79.70 \pm 1.39$ & $\mathbf{80.80 \pm 2.72}$ & $+0.79$ \\
 & Dir.\ $0.7$ & $67.94 \pm 0.69$ & $\underline{79.97 \pm 1.94}$ & $79.61 \pm 0.57$ & $79.60 \pm 1.02$ & $78.78 \pm 1.49$ & $79.59 \pm 0.72$ & $\mathbf{80.11 \pm 1.73}$ & $+0.13$ \\
 & Dir.\ $0.3$ & $67.34 \pm 0.97$ & $\underline{79.85 \pm 0.85}$ & $79.57 \pm 1.08$ & $77.11 \pm 4.36$ & $75.36 \pm 1.07$ & $78.97 \pm 3.08$ & $\mathbf{79.89 \pm 1.50}$ & $+0.03$ \\
 & Pathological & $69.25 \pm 1.44$ & $\underline{79.92 \pm 1.64}$ & $79.70 \pm 0.84$ & $79.76 \pm 0.87$ & $78.49 \pm 1.66$ & $79.67 \pm 0.83$ & $\mathbf{80.04 \pm 2.23}$ & $+0.11$ \\
\bottomrule
\end{tabular}
}
\par\smallskip
\parbox{\textwidth}{\footnotesize\raggedright Bold and underlining indicate the highest and second-highest row means. The $\pm$ values summarize variation across seeds. For collaborative methods they equal the plotted band half-widths at stage 50. $\Delta_{\rm best}$ gives the gain in percentage points over the strongest baseline before rounding. Local-only uses 50 updates.}
\end{table*}
\paragraph{Datasets and labels}
We use Concrete Crack Images for Classification (CCIC)\footnote{\url{https://data.mendeley.com/datasets/5y9wdsg2zt/2}}, SDNET2018\footnote{\url{https://digitalcommons.usu.edu/all_datasets/48/}} and CODEBRIM~\cite{vexp_codebrim2019}\footnote{\url{https://zenodo.org/records/2620293}}. Their respective training, validation and test sizes are $(28{,}000,4{,}000,8{,}000)$, $(39{,}257,5{,}621,11{,}214)$ and $(6{,}481,616,632)$. All three tasks are binary, with examples shown in Fig.~\ref{fig:dataset-samples}. CODEBRIM negatives may contain defects other than cracks. SDNET2018 retains its class imbalance, so overall accuracy alone cannot establish crack recall.

\paragraph{Local scoring model}
All methods use the same feature extractor and classifier. A fixed random orthogonal projection reduces frozen ImageNet-pretrained ResNet-18 features from 512 to 32 dimensions. Training statistics standardize the projected features. A $32\!\to\!8\!\to\!1$ network with 273 parameters, a $\tanh$ hidden layer and a sigmoid output $p_x(u)$ uses loss $\tfrac12(p_x(u)-y)^2$ and threshold 0.5. Training accesses scalar scores only. This restriction simulates a scoring interface for a differentiable model. Its bounded loss does not by itself establish global parameter smoothness. The image results are empirical. Applying the stationarity theorem to this network would also require the smoothness and oracle conditions in Section~\ref{sec:problem}.

\paragraph{Site heterogeneity}
Ten clients on a fixed ring represent inspection sites. We fix the partitions across methods and seeds. The four partitions are IID, Dirichlet with concentrations $0.7$ and $0.3$, and a pathological split. The Dirichlet splits vary class proportions at approximately equal site sizes. In the pathological split each CCIC site has a single class. For SDNET2018 the crack proportions are about $50\%$ at two sites and $6.5\%$ at eight sites. For CODEBRIM they are $90\%$ and $20\%$, respectively. These splits model differences in class prevalence across sites.

\paragraph{Baselines and evaluation}
The comparisons include 1P-DSGT-NC~\cite{mhanna2023}, ZONE-M~\cite{hajinezhad2019}, DZOVR~\cite{vexp_dzovr}, DGFM$^+$~\cite{vexp_dgfm}, ZO-MGT~\cite{vexp_zomgt} and independent one-point updates (Local-only). Within a dataset and partition, all methods share the test set and the seeded initial models. A stage is one sequential neighbor exchange. At 50 stages, the implementations of DZOVR and DGFM$^+$ have each completed 25 updates, with two exchanges per update. Local-only serves as a reference after 50 updates. 

VALUE-DFL uses $\tau=5$ on CCIC, $(10,20,20,10)$ on SDNET2018 and $(45,20,20,30)$ on CODEBRIM in the above partition order. Batching and directional averaging are method-specific. Each site model is scored on the full test set before further queries. Accuracy is averaged over sites and then over shared seeds (ten on CCIC and five on each other dataset).

\subsection{Predictive Performance and Communication Cost}\label{sec:exp-results}
\begin{figure*}[!t]
\begin{minipage}[t]{.49\textwidth}
    \centering
    \includegraphics[width=\linewidth]{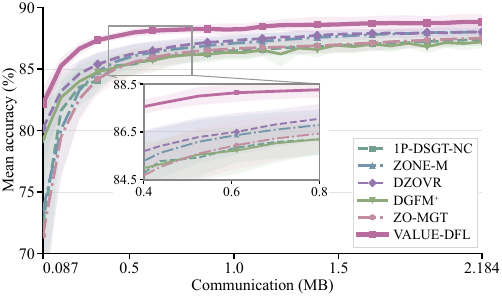}
    \caption{Macro-average test accuracy at 25 common payloads. Each of the twelve dataset--partition pairs has equal weight.}\label{fig:S4}
\end{minipage}\hfill
\begin{minipage}[t]{.49\textwidth}
    \centering
    \includegraphics[width=\linewidth]{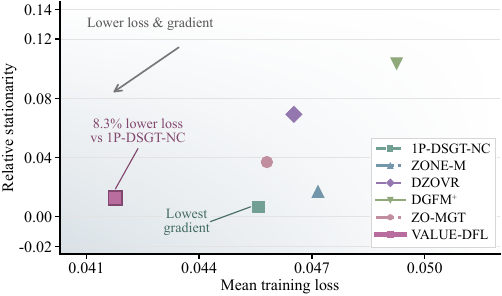}
    \caption{Mean training loss and relative squared-gradient residual after 50 stages. Lower values are preferable on both axes.}\label{fig:S5}
\end{minipage}
\end{figure*}

\paragraph{Equal communication stages}
The gains from collaboration vary by partition, as shown in Figs.~\ref{fig:CCIC}--\ref{fig:CODEBRIM}. On CCIC, the local-only mean falls from $96.98\%$ under IID sampling to $53.19\%$ when each site observes a single class. The four VALUE-DFL endpoint means lie between $98.43\%$ and $98.45\%$. Sharing model information is particularly useful here because an isolated site has no local examples of one class.

Table~\ref{tab:exp-accuracy} reports the endpoint comparisons. VALUE-DFL has the highest mean accuracy in all twelve settings. Its gain over the strongest baseline ranges from $0.51$ to $0.64$ percentage points on CCIC and from $0.15$ to $0.53$ on SDNET2018. On CODEBRIM, the corresponding accuracies range from $79.89\%$ to $80.80\%$. DZOVR is the strongest baseline under IID sampling, and 1P-DSGT-NC leads the baselines in the other three partitions. For Dirichlet $0.3$, the gain of $0.03$ percentage points is small relative to the variation across seeds. These rankings describe the observed means.

The comparison with two-point estimators also depends on what is counted. VALUE-DFL exceeds the stronger of DZOVR and DGFM$^+$ by $0.28$--$2.78$ percentage points across the twelve settings. A one-point direction costs a single evaluation, but each round also includes the table reset and all local batches. The stage-matched results alone cannot establish a saving in total queries.

\paragraph{Equal transmitted volume}
For the ten-site ring, sending a single 273-dimensional float64 vector on each directed link costs $20\times273\times8=43{,}680$ bytes per stage. The largest common payload of $2.184$ MB therefore buys 50 single-vector stages or 25 double-vector stages. Thus 1P-DSGT-NC reaches this payload in half as many stages as a single-vector method.

With equal weights for all dataset--partition pairs, VALUE-DFL leads in macro-average accuracy at all 25 shared nonzero payloads, as shown in Fig.~\ref{fig:S4}. At the largest payload its mean is $88.83\%$, compared with $88.04\%$ for ZONE-M. Thus the observed advantage persists when the comparison accounts for the number of vectors sent in each exchange. This calculation excludes setup traffic and local scoring costs.

\subsection{Deployed Stationarity and Online Tracking}\label{sec:exp-terminal}

\begin{figure*}[!t]
\begin{minipage}[t]{.49\textwidth}
    \centering
    \includegraphics[width=\linewidth]{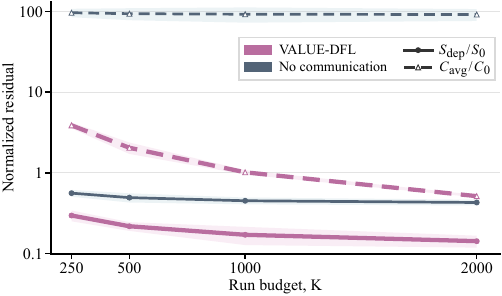}
    \caption{Stationarity and disagreement relative to their initial values. Each fixed-objective horizon uses a separate run.}\label{fig:suppS1}
\end{minipage}\hfill
\begin{minipage}[t]{.49\textwidth}
    \centering
    \includegraphics[width=\linewidth]{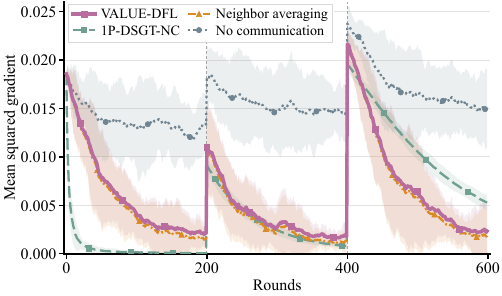}
    \caption{Online tracking over 600 deployments. Dashed lines mark target shifts at rounds 200 and 400, before the new feedback arrives.}\label{fig:objective-shifts}
\end{minipage}
\end{figure*}
\paragraph{Classification endpoints}
After 50 stages, each site's model is assessed using global training loss and normalized squared gradient, as shown in Fig.~\ref{fig:S5}. Within each dataset and partition the squared gradient is normalized by its across-seed mean at initialization. VALUE-DFL gives the lowest aggregate loss among the six collaborative methods, $0.04177$, which is $8.3\%$ below the $0.04558$ of 1P-DSGT-NC. Their ordering reverses on the relative gradient residual. VALUE-DFL ranks second at $0.01245$, behind 1P-DSGT-NC at $0.00668$. A smaller residual can accompany a larger loss because the gradient measures local first-order sensitivity. These endpoint scores complement the average over pre-query models in Theorem~\ref{thm:stationarity}.

\paragraph{Fixed-objective regression}
The regression studies use ten clients on a ring, $d=5$, $m_i=64$ and independent Gaussian observation noise with standard deviation $0.01$. To isolate the effect of coordination, the control retains the local update rule and query budget but omits graph correction and edge exchanges.
Each horizon $K\in\{250,500,1000,2000\}$ uses a separate run with horizon-dependent tuning and $(\tau,b,a)=(5,8,0.25)$. We normalize $\Sdep$ and $\Cavg$ by the shared initial values $S_0\approx0.01858$ and $C_0=0.0025$. For VALUE-DFL, both measures fall with $K$ and stay below the control values at every horizon, as shown in Fig.~\ref{fig:suppS1}. At $K=2000$, coordination reduces the stationarity residual by $66.8\%$ and disagreement by $99.4\%$. Terminal loss falls from $0.141275$ to $0.117011$, a $17.2\%$ reduction. In this experiment, closer agreement accompanies a better fit to the global objective.

\paragraph{Online regression after abrupt shifts}
The mean squared gradient at deployment is tracked across two target shifts, as shown in Fig.~\ref{fig:objective-shifts}. At rounds 200 and 400, the models still reflect observations from the preceding period. Scoring them on the new loss exposes the initial effect of each shift before any corrective updates. Each method uses $768{,}000$ training queries in 600 rounds. Each curve averages ten clients and ten seeds.

The full-run means are $0.00504$ for 1P-DSGT-NC, $0.00552$ for neighbor averaging, $0.00595$ for VALUE-DFL and $0.01559$ for isolated training. The comparison with the tracker changes after the second shift. Over rounds 400--599, VALUE-DFL gives $0.007852$, which is $30.2\%$ below the tracker's $0.011246$. Its full-run payload of $0.48$ MB is half the tracker's payload. At the same transmission volume as VALUE-DFL, neighbor averaging has a lower mean residual in each of the three periods. The gain over the tracker is confined to rounds~400--599.

\subsection{Local Computation and Network Coordination}\label{sec:exp-allocation}
\begin{figure*}[!t]
\begin{minipage}[t]{.49\textwidth}
    \centering
    \includegraphics[width=\linewidth]{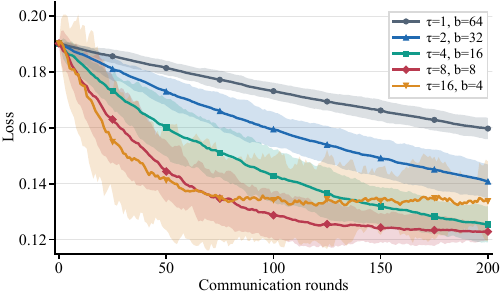}
    \caption{Deployed loss for five allocations of 64 fresh queries per site and round. Each allocation also uses 64 initialization queries.}\label{fig:S6}
\end{minipage}\hfill
\begin{minipage}[t]{.49\textwidth}
    \centering
    \includegraphics[width=\linewidth]{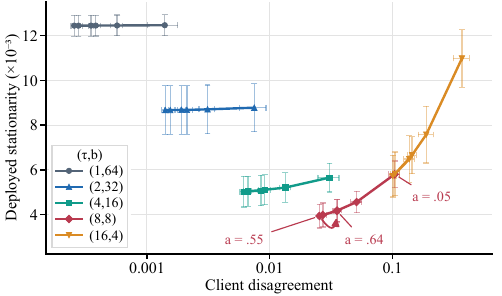}
    \caption{Mean disagreement and deployed stationarity for five local allocations and six consensus gains. The minima occur at different allocations.}\label{fig:allocation-consensus}
\end{minipage}
\end{figure*}

The query count in \eqref{eq:queries} permits a controlled comparison of frequent small updates with a single large-batch step. Each allocation fixes $\tau b=64$ and $(\eta,\mu,\rho)=(0.05,0.2,1)$, with $\theta$ adjusted to keep $a=0.4$. The pairs $(\tau,b)$ range from $(1,64)$ to $(16,4)$, as shown in Fig.~\ref{fig:S6}. Each 200-round run uses normalized Rademacher directions, $256{,}000$ queries including resets and $4{,}000$ directed vector messages.

Across 20 seeds, moving from $(1,64)$ to $(8,8)$ lowers the mean terminal loss from $0.15976$ to $0.12291$, a $23.1\%$ reduction. Increasing the local-step count to sixteen raises the loss to $0.13377$, $8.8\%$ above the eight-step result. Increasing $\tau$ changes both the accumulated objective step $\tau\alpha$ and the sampling factor $\gamma_i$ through the smaller batch. The comparison measures their combined effect at fixed cost.

The same allocations are tested with spherical directions and six consensus gains from $0.05$ to $0.64$. Each 400-round run uses $512{,}000$ queries and sends $320{,}000$ bytes. Both criteria average the pre-query deployments. At $a=0.55$, $(1,64)$ minimizes disagreement and $(8,8)$ minimizes the stationarity residual, as shown in Fig.~\ref{fig:allocation-consensus}. The latter allocation reduces the residual from $0.012447$ to $0.003932$ at the same gain, a decrease of $68.4\%$. For $(8,8)$ both measures fall between $a=0.05$ and $0.55$ and rise again at $0.64$. The ring has $\lambda_N=4$, so \eqref{eq:stable-range} permits $a<2/3$. Proximity to that stability limit need not improve the finite-time response.

\subsection{Paired Memory Ablation and Deployed Loss}\label{sec:paired}
A separate two-shift study records the global loss and squared gradient at every deployment. Its 20 paired seeds are independent of the ten runs in Fig.~\ref{fig:objective-shifts}. Within each seed all methods share data, initial models and corresponding random draws. The three edge-based variants use $(\tau,\eta,\mu,a)=(8,0.05,0.2,0.4)$. Omitting the reset frees 64 evaluations per site per round. A fresh batch of 16 spends that budget in full, while a batch of eight keeps the number of fresh queries per step unchanged.

Table~\ref{tab:paired} separates the contribution of coordination from that of memory. VALUE-DFL reduces mean loss by $24.6\%$ relative to isolated training. At equal query and communication costs, the mean difference in loss between VALUE-DFL and the memory-free variant is $0.00226$ (paired $95\%$ interval $[-0.00059,0.00510]$). The difference is $0.00493$ before the first shift, $0.00240$ in the middle period and $-0.00056$ in the last period. The full-run interval includes zero. The batched tracker minimizes mean loss at twice the communication cost.
\begin{table}[!t]
\centering
\caption{Online regression over 600 rounds and 20 paired seeds.}\label{tab:paired}
\footnotesize
\setlength{\tabcolsep}{2.5pt}
\renewcommand{\arraystretch}{1.14}
\begin{tabular*}{\columnwidth}{@{}l@{\extracolsep{\fill}}rrrr@{}}
\toprule
Method & Queries & MB & Mean loss & $\Sdep$\\
\midrule
VALUE-DFL & 128 & 0.48 & 0.15833 & 0.01425\\
No memory, $b=16$ & 128 & 0.48 & 0.15607 & 0.01376\\
No memory, $b=8$ & 64 & 0.48 & 0.15692 & 0.01392\\
Neighbor averaging & 128 & 0.48 & 0.15742 & 0.01411\\
Batched 1P-DSGT-NC & 128 & 0.96 & 0.15515 & 0.01355\\
Isolated training & 128 & 0 & 0.21012 & 0.01957\\
\bottomrule
\end{tabular*}\par\smallskip
\parbox{\columnwidth}{\raggedright Queries are per site and round. MB gives total transmitted volume. Both metrics average all pre-query deployments and seeds.}
\end{table}

The variance comparison in Remark~\ref{rem:criterion} holds the current state and fresh batch size fixed. At each sampled state, the covariance of the table with the conditional component means falls short of the threshold for variance reduction. This observation helps explain why the improvement over isolated training cannot be attributed to memory alone. Supplement~V details the loss trajectories, paired intervals and variance estimates.

\section{Conclusion}
This paper established a finite-time stationarity bound for decentralized online learning at the models inspection sites deploy before receiving feedback. A Lyapunov estimate for the second-order disagreement dynamics and a batch-dependent bound on noisy component memories separate network error from displacement during local training. The resulting guarantees quantify the exchange frequency sufficient for a given variation budget and characterize tracking under persistent drift. Across three crack detection tasks, VALUE-DFL attained the highest macro-average accuracy at shared communication payloads and the lowest aggregate endpoint loss. In robust regression, reallocating local updates and batch sizes improved deployed solutions at fixed cost. The memory ablation shows that fresh queries can use the same budget effectively when stored observations carry substantial noise. An important next step is to evaluate online adaptation under measured changes in inspection workloads across independently operated sites.

\bibliographystyle{IEEEtran}
\bibliography{references}

\end{document}


\title{Supplementary Material for\\[.25em]{\Large VALUE-DFL: Communication-Limited\\Decentralized Learning for Concrete Crack Detection\\in Computational Social Systems\endgraf}}
\author{Mengkai~Zhu\textsuperscript{1}, Mengli~Wei\textsuperscript{1}, Yufei~Huang\textsuperscript{1}, Zhangli~Hu\textsuperscript{2,4}, Zhiqiang~Ge\textsuperscript{1,3,4},\\
Wenwu~Yu\textsuperscript{1,3}, Duxin~Chen\textsuperscript{1,3,4*}, and Jiaping~Liu\textsuperscript{2,4*}%
\thanks{\textsuperscript{1}School of Mathematics, Southeast University, Nanjing 210096, China.}%
\thanks{\textsuperscript{2}School of Materials Science and Engineering, Southeast University, Nanjing 210096, China.}%
\thanks{\textsuperscript{3}Jiangsu Province Scientific Research Center for Applied Mathematics, Southeast University, Nanjing 210096, China.}%
\thanks{\textsuperscript{4}State Key Laboratory of Major Infrastructure Engineering Materials, Southeast University, Nanjing 210096, China.}%
\thanks{\textsuperscript{*}Duxin Chen and Jiaping Liu are the corresponding authors.}}
\maketitle
\setlength{\abovedisplayskip}{4pt plus 2pt minus 1pt}
\setlength{\belowdisplayskip}{4pt plus 2pt minus 1pt}
\noindent\emph{Reading guide.} Sections I--IV give proofs for the main paper. Section V details the cost calculations and the independent paired experiment. Unprefixed result, equation, figure and table numbers refer to the main paper. Supplementary equations, figures and tables carry the prefix S.

\section{Estimator Moments and Memory}\label{app:estimator}
\subsection{One-point expansion and conditioning}
Fix a pre-query history and a possible queried component, and abbreviate $x=\phi_{i,k}^t$, $f=f_{i,h,k}$. Smoothness on the required perturbation segment gives
\begin{equation*}
 f(x+\mu z)=f(x)+\mu\ip{\nabla f(x)}z+\epsilon(z),
 \quad |\epsilon(z)|\le\tfrac L2\mu^2\norm z^2.
\end{equation*}
Centering the observation noise conditional on both the history and $z$ removes its contribution to $\E[z\widetilde f]$. The constant term disappears by $\E z=0$, and isotropy gives $\E[zz^\top]\nabla f=c_z\nabla f$. Thus $\E q=\mu\nabla f(x)+c_z^{-1}\E[z\epsilon(z)]$. The final term has norm at most $LR_z^3\mu^2/(2c_z)$. Also,
\begin{equation*}
 \E[\norm q^2\mid\mathcal F]
 \le c_z^{-2}\E[\norm z^2 M_o^2\mid\mathcal F]\le B_q.
\end{equation*}
The same reasoning applies to each initialization query using its own pre-query history.

For fixed realized memory, each component has batch inclusion probability $b_i/m_i$. Summing its contribution proves \MainEq{eq:memory-cancel}. The conditional mean of the sampled $q$ average is the component average of the preceding Taylor means. The memory terms cancel and the average query bias after scaling by $1/\mu$ has norm at most $B_b\mu$, proving \MainEq{eq:v-mean}.

\subsection{Unconditional memory and estimator moments}
Put $p=b_i/m_i$ and suppress client/round indices. The update of a fixed memory entry is either retention or replacement. Conditioning before sampling and using the query-moment bound on replacement gives
\begin{align*}
 \E\norm{a_h^{t+1}}^2
 &\le(1-p)\E\norm{a_h^t}^2+pB_q\le B_q,
\end{align*}
by induction from initialization. The inclusion event is uniform conditional on the history, which suffices. The current iterate may depend on previous sampled components and noises.

Write $v=Q+R$, where $Q$ is the sampled query average and $R=\bar a-b^{-1}\sum_{h\in\mathcal B}a_h$. Jensen's inequality gives $\E\norm Q^2\le B_q$. For $m>1$, sampling without replacement gives
\begin{align*}
 \E[\norm R^2\mid\mathcal F]
 &=\frac{m-b}{b(m-1)}\frac1m\sum_h\norm{a_h-\bar a}^2,\\
 \E\norm R^2&\le\gamma_i B_q.
\end{align*}
For $m=1$, $R=0$. Minkowski's inequality in the space of square-integrable random vectors therefore yields
\begin{equation*}
 (\E\norm v^2)^{1/2}\le(\E\norm Q^2)^{1/2}+(\E\norm R^2)^{1/2}
 \le(1+\sqrt{\gamma_i})\sqrt{B_q}.
\end{equation*}
Since $0\le\gamma_i\le1$, this proves the stated $B_v\le4B_q$. The conditional variance identity implies
\begin{equation*}
 \E\norm{v-\E[v\mid\mathcal F]}^2
 =\E\norm v^2-\E\norm{\E[v\mid\mathcal F]}^2\le B_v.
\end{equation*}
These moment statements average over the randomness that generated and refreshed the table. They therefore apply to observation noise with unbounded support.

\subsection{Proof of Proposition~\MainRef{prop:variance}}
Write $q_h=M_h+\xi_h$. Conditional on the history and a selected batch, the $\xi_h$ have mean zero, are independent, and have conditional second moments $s_h^2$. Hence
\begin{equation*}
 v-\frac1m\sum_hM_h
 =\left(\frac1b\sum_{h\in\mathcal B}d_h-\bar d\right)
  +\frac1b\sum_{h\in\mathcal B}\xi_h.
\end{equation*}
The cross term has conditional expectation zero. The second term contributes
$b^{-2}\E_{\mathcal B}\sum_{h\in\mathcal B}s_h^2=(bm)^{-1}\sum_hs_h^2$.
For $m>1$, put $e_h=d_h-\bar d$, so $\sum_he_h=0$. The indicator variables $I_h$ satisfy $\E I_h=\frac bm$ and $\E(I_hI_j)=\frac{b(b-1)}{m(m-1)}$ for $(h\ne j)$.
Because $\sum_{h\ne j}\ip{e_h}{e_j}=-\sum_h\norm{e_h}^2$,
\begin{align*}
 \E\left\|\frac1b\sum_hI_he_h\right\|^2
 &=\frac1{b^2}\left(\frac bm-\frac{b(b-1)}{m(m-1)}\right)
       \sum_h\norm{e_h}^2\\
 &=\frac{m-b}{b(m-1)}\frac1m\sum_h\norm{e_h}^2.
\end{align*}
For $m=b=1$, the sampling term is identically zero and only $s_1^2$ remains. These observations prove \MainEq{eq:variance} in all cases.

\subsection{Variance comparison in Remark~\MainRef{rem:criterion}}
At the same pre-step history, the estimator without a table is the special case $a_h=0$ for all $h$. The two estimators have identical conditional means. Their fresh-query terms agree when the batch size and direction law agree. For $\widetilde M_h=M_h-\bar M$ and $\widetilde a_h=a_h-\bar a$, the remaining difference is
\begin{align*}
 &\frac{\gamma}{m}\sum_h\bigl(\norm{\widetilde M_h-\widetilde a_h}^2-
                         \norm{\widetilde M_h}^2\bigr)\\
 &\qquad=\frac{\gamma}{m}\sum_h
 \bigl(\norm{\widetilde a_h}^2-2\ip{\widetilde M_h}{\widetilde a_h}\bigr).
\end{align*}
For $b=m$, both sampling terms vanish. Otherwise $\gamma>0$ and a strict reduction requires the centered covariance to exceed half the table variance. Comparing trajectories trained with different batches also involves changes in the fresh-query term and in the states at which subsequent queries occur.

\subsection{Memory calibration in Remark~\MainRef{rem:memory-limit}}
For independent initialization entries with common mean $M$ and centered second moment $\sigma_q^2$,
\begin{equation*}
 \E\!\left[\frac1m\sum_h\norm{a_h-\bar a}^2\right]
 =(1-1/m)\sigma_q^2.
\end{equation*}
Substitution into \MainEq{eq:variance} gives $(m-b)\sigma_q^2/(bm)+\sigma_q^2/b=(2/b-1/m)\sigma_q^2$. The $m=b=1$ case follows directly. By independence, the plain average has centered second moment $\sigma_q^2/b$. The two expressions use the same number of fresh queries. The memory estimator also uses $m$ initialization queries.

\subsection{Proof of Lemma~\MainRef{lem:sphere-bias}}
For uniform $u$ in the unit ball and uniform $z$ on its sphere, differentiation under the bounded local integral and the divergence theorem give
\begin{equation*}
 \nabla f_\mu(x)=\E_u\nabla f(x+\mu u)
 =\frac d\mu\E_z[zf(x+\mu z)].
\end{equation*}
The radius of $u$ has density $dr^{d-1}$ on $[0,1]$, so $\E\norm u=d/(d+1)$. Smoothness therefore implies
\begin{equation*}
 \norm{\nabla f_\mu(x)-\nabla f(x)}
 \le L\mu\E\norm u=\frac{Ld}{d+1}\mu.
\end{equation*}
Conditional noise centering removes the observation perturbation, proving \MainEq{eq:sphere-bias}. The case $d=1$ is the same endpoint identity on $[-1,1]$. Memory cancellation transfers this component bias bound to $v/\mu$.

\section{Edge Recursion, Modes, and Input Gains}\label{app:network}
\subsection{Proof of the edge invariant and stacked identities}
At $k=0$, $z_{ij,0}+z_{ji,0}=\rho(x_{i,0}+x_{j,0})$. Adding the two directed versions of \MainEq{eq:edge} gives the same identity at $k+1$, independent of the preceding values. Summing \MainEq{eq:penalty} over clients then cancels each undirected edge contribution against the degrees. Direct substitution of the initialization also gives $p_{i,0}=0$ individually.

For the node recursion, use the invariant to replace
$z_{ji,k}=\rho(x_{i,k}+x_{j,k})-z_{ij,k}$ in \MainEq{eq:edge}. This gives
\begin{equation*}
 z_{ij,k+1}=z_{ij,k}-\tfrac\rho2(x_{i,k}+x_{j,k})
                  +\rho x_{j,k+1}.
\end{equation*}
Substituting into $p_{i,k+1}$ and collecting the degree and neighbor terms yields
\begin{align*}
 p_{i,k+1}-p_{i,k}
 ={}&\rho\sum_{j\in\mathcal N_i}(x_{i,k+1}-x_{j,k+1})\\
 &-\tfrac\rho2\sum_{j\in\mathcal N_i}(x_{i,k}-x_{j,k}).
\end{align*}
This proves \MainEq{eq:penalty-recursion}. Summing the $\tau$ local updates with the same $p_{i,k}$ proves \MainEq{eq:x-recursion}. Since $\Pi\mathbf p_k=\mathbf p_k$, projecting the latter and substituting into the former gives
\begin{align*}
 E_{k+1}&=E_k-aU_k+W_k,\\
 U_{k+1}&=\tfrac12\mathsf L E_k+(I-a\mathsf L)U_k+\mathsf L W_k.
\end{align*}
Both components remain in the disagreement subspace. This proves \MainEq{eq:system} with its stated signs and factors.

\subsection{Modal stability and the explicit certificate}
Let $s=a\lambda$. For the real monic polynomial $r^2+br+c$ with $b=s-2$ and $c=1-s/2$, the strict second-order Jury conditions are $1+b+c=s/2>0$, $1-c=s/2>0$, and $1-b+c=4-3s/2>0$.
Their intersection is exactly $0<s<8/3$. At $s=0$ a root is one. At $s=8/3$ a root is minus one. Strict stability excludes both endpoints.

To compute the certificate, put $H=\left[\begin{smallmatrix}h&j\\j&\ell\end{smallmatrix}\right]$ in $A_\lambda^\top H A_\lambda-H=-I$. Its independent equations are
\begin{align*}
 \lambda j+\tfrac{\lambda^2}4\ell&=-1,\\
 -ah-\tfrac32a\lambda j+\tfrac\lambda2(1-a\lambda)\ell&=0,\\
 a^2h-2a(1-a\lambda)j+
 [(1-a\lambda)^2-1]\ell&=-1.
\end{align*}
Their solution is
\begin{align}
 h_{11}&=\frac{-4a^3\lambda^2+8a^2\lambda-a\lambda^2+8a+4\lambda}
 {a^2\lambda(8-3a\lambda)},\notag\\
 h_{12}&=\frac{2(2a^2\lambda-6a-\lambda)}{a\lambda(8-3a\lambda)},\label{eq:explicit-H}\\
 h_{22}&=\frac{4(-a^2\lambda+4a+2\lambda)}{a\lambda^2(8-3a\lambda)}.\notag
\end{align}
Direct substitution verifies \MainEq{eq:lyapunov}. The determinant is
\begin{equation*}
 \det H_\lambda=
 \frac{4(a^2\lambda^2+4a^2+4a\lambda+\lambda^2)}
 {a^3\lambda^3(8-3a\lambda)}>0.
\end{equation*}
Also $h_{22}>0$ because its numerator is $4[a(4-a\lambda)+2\lambda]>0$. The determinant and $h_{22}$ establish positive definiteness. The stable-mode series $H_\lambda=\sum_{j=0}^{\infty}(A_\lambda^j)^\top A_\lambda^j$ is the unique solution. The difference of two solutions equals $(A_\lambda^n)^\top$ times that difference times $A_\lambda^n$ and tends to zero. It also shows $H_\lambda\succeq I_2$. Orthogonal coordinate changes preserve these identities when the modal matrices are assembled into $H_A$.

\subsection{Squared-energy estimate}
For the restricted matrices in \MainEq{eq:system}, define
\begin{align}
 c_W&=2\norm{A_\perp^\top H_AB_\perp}_2^2+
             \norm{B_\perp^\top H_AB_\perp}_2,\notag\\
 C_\perp&=2\max\{1,\rho^2\}\max\{1,c_W\}.\label{eq:Cperp}
\end{align}
Cauchy--Schwarz over local steps, followed by Lemma~\MainRef{lem:estimator}, gives
\begin{equation*}
 \E\norm{W_k}^2\le\eta^2\sum_i\tau\sum_t\E\norm{v_{i,k}^t}^2
 \le N\tau^2\eta^2B_v.
\end{equation*}
For $V_k^H=\norm{D_k}_{H_A}^2$, the exact Lyapunov identity gives
\begin{align*}
 V_{k+1}^H-V_k^H={}&-\norm{D_k}^2
 +2D_k^\top A_\perp^\top H_AB_\perp W_k\\
 &+W_k^\top B_\perp^\top H_AB_\perp W_k.
\end{align*}
The cross term is bounded by
\begin{equation*}
 \tfrac12\norm{D_k}^2+
 2\norm{A_\perp^\top H_AB_\perp}_2^2\norm{W_k}^2.
\end{equation*}
Taking expectations now gives
\begin{equation*}
 \E V_{k+1}^H-\E V_k^H\le-\tfrac12\E\norm{D_k}^2+c_W\E\norm{W_k}^2.
\end{equation*}
Telescope, discard the nonnegative terminal energy, and use
$\norm{E_k}^2+\norm{\mathbf p_k}^2\le\max\{1,\rho^2\}\norm{D_k}^2$.
Dividing by $N$ gives \MainEq{eq:energy-bound} with \eqref{eq:Cperp}. The pathwise quadratic inequality also covers state-dependent inputs.

\subsection{Root-energy estimate}
The same identity implies
\begin{equation*}
 \norm{A_\perp d}_{H_A}^2=\norm d_{H_A}^2-\norm d^2
 \le(1-h_+^{-1})\norm d_{H_A}^2.
\end{equation*}
Set $s_k=(N^{-1}\E\norm{D_k}_{H_A}^2)^{1/2}$. Applying the triangle inequality in the Hilbert space of square-integrable random vectors to \MainEq{eq:system} gives $s_{k+1}\le r_Hs_k+b_H\tau\eta\sqrt{B_v}$.
Writing $c=b_H\tau\eta\sqrt{B_v}$ and iterating gives
$s_k\le r_H^ks_0+c\sum_{j=0}^{k-1}r_H^j$.
Consequently, $\sum_{k=0}^{K-1}s_k\le\frac{s_0+Kc}{1-r_H}$.
Since $s_0=\sqrt{\calD_0}$,
$\sqrt{\calC_k}\le s_k/\sqrt{h_-}$, and
$\sqrt{\calP_k}\le\rho s_k/\sqrt{h_-}$, \MainEq{eq:root-bound} follows. The factor $\rho$ is required because the state uses $U=\mathbf p/\rho$.

\section{Nonconvex Descent and Deployment Transfer}\label{app:stationarity}
\subsection{Proof of Lemma~\MainRef{lem:drift}}
Summing the first $t$ local updates gives, pathwise,
\begin{equation*}
 \phi_{i,k}^t=x_{i,k}-\eta\sum_{s<t}v_{i,k}^s-t\theta p_{i,k}.
\end{equation*}
Average over clients and use $\sum_i p_{i,k}=0$ to obtain \MainEq{eq:mean}. Subtracting that mean from the identity separates initial disagreement, the centered accumulated objective input and the frozen graph correction. The squared three-term inequality and the contraction property of centering yield
\begin{align*}
 \E S_{k,t}
 &\le3\calC_k+\frac{3\eta^2}{N}\E\norm{\Pi\col_i(\sum_{s<t}v_{i,k}^s)}^2
          +3t^2\theta^2\calP_k\\
 &\le3\calC_k+3t^2\eta^2B_v+3t^2\theta^2\calP_k.
\end{align*}
Cauchy--Schwarz over $t$ terms and $\E\norm{\bv_k^s}^2\le B_v$ also give $\E\norm{\bphi_k^t-\bx_k}^2\le t^2\eta^2B_v$.

For each $k,t$, the $L$-Lipschitz gradient and the squared two-term inequality imply
\begin{align*}
 \frac1N\sum_i\norm{\nabla F_k(x_{i,k})}^2
 &\le2\norm{\nabla F_k(\bphi_k^t)}^2\\
 &\quad+\frac{2L^2}{N}\sum_i\norm{x_{i,k}-\bphi_k^t}^2.
\end{align*}
The last distance average is exactly
$N^{-1}\norm{E_k}^2+\norm{\bx_k-\bphi_k^t}^2$ because the client deviations sum to zero. Taking expectations and averaging over $k,t$, with $\tau^{-1}\sum_{t<\tau}t^2=s_2$, proves \MainEq{eq:deployment-transfer}.

\subsection{Conditional descent and integrability}
Fix the pre-step history. Set $y=\bphi_k^t$, $g=\nabla F_k(y)$ and
\begin{equation*}
 e=\frac1N\sum_i[\nabla f_{i,k}(\phi_{i,k}^t)-\nabla f_{i,k}(y)]
   +\frac1N\sum_i b_{i,k}^t.
\end{equation*}
Then $\E[\bv_k^t\mid\mathcal F_{k,t}]=\mu(g+e)$ and
$\norm e^2\le2L^2S_{k,t}+2B_b^2\mu^2$.
The descent lemma and total expectation in \MainEq{eq:mean} give
\begin{align*}
 &\E[F_k(\bphi_k^{t+1})-F_k(y)]\\
 &\quad\le-\alpha\E\norm g^2-\alpha\E\ip ge
       +\frac L2\eta^2 B_v\\
 &\quad\le-\frac\alpha2\E\norm g^2
       +\alpha L^2\E S_{k,t}+\alpha B_b^2\mu^2
       +\frac L2\eta^2B_v.
\end{align*}
Here $-\ip ge\le(\norm g^2+\norm e^2)/2$. We use the second-moment bound on $\bv$ from Lemma~\MainRef{lem:estimator} only after taking total expectation.

At finite $K$, the estimator moments and linear edge recursion imply finite second moments of all states. On the declared convex region, smoothness bounds the gradient linearly and the objective quadratically relative to the deterministic initial mean. All terms above are therefore integrable. For an exogenous random loss sequence the argument is conditioned on its realization. Uniform deterministic bounds give the same unconditional conclusion.

\subsection{Objective-variation telescope}
Within round $k$ the objective is fixed, and $\bphi_k^\tau=\bx_{k+1}$. Thus the sum of objective decreases is exactly
\begin{align}\label{eq:nc-telescope}
 &\sum_{k=0}^{K-1}[F_k(\bx_k)-F_k(\bx_{k+1})]\notag\\
 &=F_0(\bx_0)-F_{K-1}(\bx_K)\notag\\
 &\quad+\sum_{k=1}^{K-1}[F_k(\bx_k)-F_{k-1}(\bx_k)]
 \le\Delta_K.
\end{align}
All $\bx_k$, including $\bx_K$, lie in $\mathcal R$, so both the lower bound and the variation estimates apply.

Sum \MainEq{eq:one-step-descent}, use \eqref{eq:nc-telescope}, and divide by $K\tau\alpha/2$. The result is
\begin{equation*}
 \Sint\le\frac{2\Delta_K}{K\tau\alpha}+2B_b^2\mu^2
 +\frac{L\eta^2B_v}{\alpha}
 +\frac{2L^2}{K\tau}\sum_{k,t}\E S_{k,t}.
\end{equation*}
Since $\eta^2/\alpha=\alpha/\mu^2$, averaging \MainEq{eq:drift-square} proves \MainEq{eq:internal-bound}. Combining it with \MainEq{eq:deployment-transfer} gives the explicit intermediate bound
\begin{align*}
 \Sdep\le{}&\frac{4\Delta_K}{K\tau\alpha}+4B_b^2\mu^2
 +\frac{2L\alpha B_v}{\mu^2}+14L^2s_2\eta^2B_v\\
 &+14L^2\Cavg+12L^2s_2\theta^2\Pavg.
\end{align*}
The last two terms are at most $C_{\rm dep}(\Cavg+\Pavg)$. Substituting the averaged network-energy bound proves Theorem~\MainRef{thm:stationarity}.

\subsection{Proof of Corollary~\MainRef{cor:static-nc}}
Set $\alpha_0=\eta_0\mu_0$. With fixed objectives and \MainEq{eq:static-tuning}, the first three terms of \MainEq{eq:main-nc-bound} have the common factor $K^{-1/3}$ and coefficients
\begin{equation*}
 \frac{4\Delta_0}{\tau\alpha_0},\qquad
 4B_b^2\mu_0^2,\qquad
 \frac{2L\alpha_0B_v}{\mu_0^2}.
\end{equation*}
The remaining terms equal $K^{-1}$ times the constant
\begin{equation*}
 14L^2s_2\eta_0^2B_v+C_{\rm dep}C_\perp(\calD_0+\tau^2\eta_0^2B_v).
\end{equation*}
All coefficients are uniform under the stated conditions. Equation~\MainEq{eq:average-consensus} similarly gives $\Cavg=O(K^{-1})$. This proves \MainEq{eq:static-rates} for both permitted direction laws.

\subsection{Known-budget, variation-blind, and persistent-drift proofs}
For Corollary~\MainRef{cor:dynamic-nc}, write $r=r_K\ge1/K$. Since $\mathcal V_K\le\overline{\mathcal V}_K$,
\begin{equation*}
 \Delta_K\le\max\{\Delta_0,1\}(1+\overline{\mathcal V}_K)
 =\max\{\Delta_0,1\}Kr.
\end{equation*}
Substitution into \MainEq{eq:main-nc-bound} gives $O(r^{1/3})$ for each of its first three terms and $O(r+K^{-1})$ for its remaining terms. The total is therefore $O(r^{1/3}+r+K^{-1})$. If $r\le1$, then $K^{-1}\le r\le r^{1/3}$, giving the simplified $O(r^{1/3})$ rate. The averaged energy bound gives $O(K^{-1}+r)$ for disagreement. This proves \MainEq{eq:dynamic-rates}.

For variation-blind tuning, only the objective-gap term changes relative to the static substitution. It is proportional to $(\Delta_0+\mathcal V_K)K^{-1/3}$. This proves \MainEq{eq:blind-rate} and its stated vanishing condition. Finally, with fixed parameters, take the limsup in \MainEq{eq:main-nc-bound}. The initial-gap and initial-energy terms vanish, while $\limsup\mathcal V_K/K\le v$ produces $4v/(\tau\alpha)$. The remaining terms are constant, proving Corollary~\MainRef{cor:tracking}.

\subsection{Dependence on the number of local steps}
In Corollary~\MainRef{cor:joint}, $B_K\ge1$ bounds one plus the realized variation. The matrix $A_\perp$ depends on $a$ and the graph, which remain fixed as $\tau$ changes. Thus $H_A$ and $C_\perp$ remain fixed. In \MainEq{eq:main-nc-bound}, $s_2\theta^2$ stays bounded, whereas $s_2\eta^2$ and $\tau^2\eta^2$ are both $O(\tau^2B_K/T)$. Requiring this last order to be at most $O((B_K/T)^{1/3})$ gives $\tau=O((T/B_K)^{1/3})$. When a change in the exchange interval also changes the sequence of deployment objectives, the variation bound must apply to the resulting sequence. The schedule holds $\tau$ fixed within each run.

\section{Proof of the Globally Admissible Loss Class}\label{app:applicability}
Suppress component indices and write $r=a^\top x-y$, $u=r/s$, and $f(x)=1-\exp(-u^2/2)$. Direct differentiation gives
\begin{align}\label{eq:robust-derivatives}
 \nabla f(x)&=\frac r{s^2}\exp(-r^2/(2s^2))a,\notag\\
 \nabla^2 f(x)&=\frac{1-u^2}{s^2}\exp(-u^2/2)aa^\top.
\end{align}
The scalar factor obeys $|(1-u^2)\exp(-u^2/2)|\le1$. On $u^2\le1$ this is immediate. On $u^2\ge1$ the largest value of $(u^2-1)\exp(-u^2/2)$ is $2\exp(-3/2)<1$. Hence $\norm{\nabla^2 f(x)}_2\le\norm a^2/s^2\le A^2/s^2$ globally. For $a\ne0$ and $|r|>s$, the curvature along $a$ is strictly negative, showing nonconvexity. Also $0\le f(x)<1$, so every global average is bounded below by zero.

At any adaptive query, conditional centering and the conditional variance bound give
\begin{align*}
 &\E[|f(x+\mu z)+\zeta|^2\mid\mathcal F,z]\\
 &\quad=|f(x+\mu z)|^2+\E[\zeta^2\mid\mathcal F,z]
 \le1+\sigma_o^2.
\end{align*}
The estimate is independent of the query location and therefore applies with Gaussian observation noise.

For the label derivative, $|\partial f/\partial y|=|u|\exp(-u^2/2)/s$. Its maximum is $1/(s\sqrt{\mathrm e})$, so the mean-value theorem yields, uniformly in $x$,
\begin{equation*}
 |f_{i,h,k}(x)-f_{i,h,k-1}(x)|
 \le\frac{|y_{i,h,k}-y_{i,h,k-1}|}{s\sqrt{\mathrm e}}.
\end{equation*}
Average over components and clients, take the supremum, and sum over rounds to obtain \MainEq{eq:robust-variation}. Here the feature vectors and scale are fixed, as assumed in Proposition~\MainRef{prop:admissible-class}. Uniform boundedness of the losses and fixed initial network energy complete the stated horizon-uniformity claims.

\section{Experiments and Additional Results}\label{app:experiments}
\subsection{Communication and evaluation costs}
The image experiments use two comparison points. Table~\MainRef{tab:exp-accuracy} holds the number of sequential communication stages fixed. The second comparison fixes the cumulative transmission volume, as shown in Fig.~\MainRef{fig:S4}. A ten-site ring has 20 directed links. Each vector contains 273 double-precision scalars. We count decimal MB and exclude headers, setup and local computation.

\begin{table}[!b]
\centering
\caption{Image study. Communication per directed link and network payload by stage 50.}\label{tab:costs}
\footnotesize
\setlength{\tabcolsep}{3pt}
\renewcommand{\arraystretch}{1.10}
\begin{tabular*}{\columnwidth}{@{\extracolsep{\fill}}lrrr@{}}
\toprule
Method & Stages/update & Vectors/stage & MB\\
\midrule
VALUE-DFL & $1/\tau$ & 1 & 2.184\\
ZONE-M & 1 & 1 & 2.184\\
DZOVR & 2 & 1 & 2.184\\
DGFM$^+$ & 2 & 1 & 2.184\\
1P-DSGT-NC & 1 & 2 & 4.368\\
ZO-MGT & 1 & 2 & 4.368\\
\bottomrule
\end{tabular*}
\end{table}
Under the accounting in Table~\ref{tab:costs}, $87{,}360j$ bytes correspond to $2j$ single-vector stages or $j$ double-vector stages, $j=1,\ldots,25$. At 2.184 MB, ZONE-M and VALUE-DFL have each completed 50 communication stages. This corresponds to 50 local updates for ZONE-M and $50\tau$ for VALUE-DFL. Here the DGFM$^+$ implementation uses two stages per update. The average assigns weight $1/12$ to each dataset--partition pair after averaging over sites and seeds within that pair. The bands describe variation across seeds. A paired comparison would require the seed-level differences. The widths alone do not determine their variance.

For VALUE-DFL, \MainEq{eq:queries} gives a network total of $K\sum_i m_i+K\tau\sum_i b_i$ component queries for a constant local-step count. Resetting the table over 50 stages requires $1{,}400{,}000$ queries for CCIC and $1{,}962{,}850$ for SDNET2018. For CODEBRIM, the corresponding count is $324{,}050r$, where $r=16,8,4,8$ for the IID, Dirichlet $0.7$, Dirichlet $0.3$ and pathological partitions, respectively. Local updates require additional queries. The image comparisons therefore quantify accuracy at a given communication budget without asserting equal computation.

For regression, one five-dimensional vector per directed edge costs 800 bytes per round. Each run uses $10K(64+5\cdot8)=1040K$ training queries in the fixed-objective experiment shown in Fig.~\MainRef{fig:suppS1}. The corresponding counts per method and setting are $768{,}000$, $256{,}000$ and $512{,}000$, respectively, for the experiments shown in Figs.~\MainRef{fig:objective-shifts}, \MainRef{fig:S6} and \MainRef{fig:allocation-consensus}. The loss study below generates its own data and observation noise. Its trajectories are independent of those in Fig.~\MainRef{fig:objective-shifts}.

\begin{figure*}[!t]
\centering
\includegraphics[width=.95\textwidth]{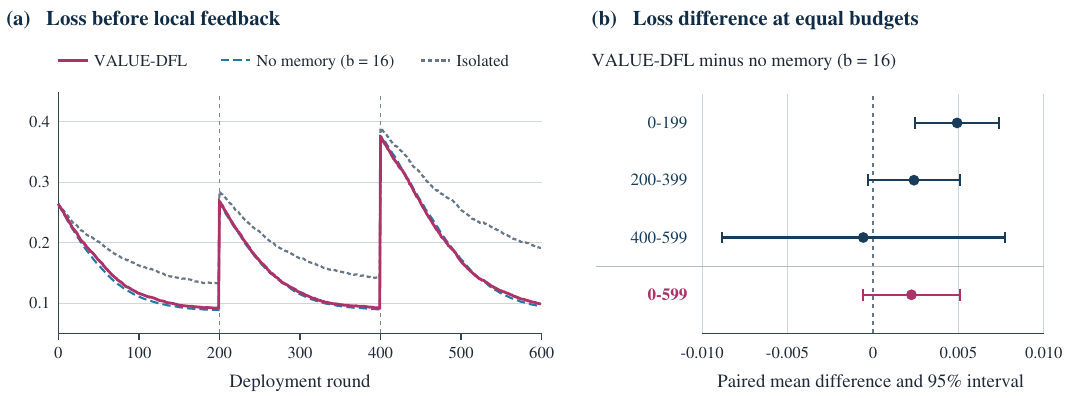}
\caption{Deployed loss in the independent paired study. (a) Each point averages the current global loss at ten pre-query models over 20 seeds. Dashed vertical lines mark changes in the target. (b) Each dot compares VALUE-DFL with the memory-free method at equal cost. Horizontal bars give pointwise paired 95\% intervals across seeds. Positive differences favor the memory-free method.}\label{fig:loss-paired}
\end{figure*}

\subsection{Paired study of memory in online regression}
\paragraph{Data and objective}
Use the loss in \MainEq{eq:robust-loss} with $s=1$ and 64 components at each of ten sites. Each feature $a_{ih}$ is an independent standard Gaussian vector in $\R^5$ normalized to unit length. Give each site an offset $u_i\sim\mathcal N(0,0.25^2I_5)$. For period $\ell=\lfloor k/200\rfloor$ define
\begin{align*}
 y_{ih,k}&=a_{ih}^{\top}(w_\ell+u_i)+0.05 n_{ih}
                +3\,\mathbf{1}_{\{h\le4\}}\,\xi_{ih},\\
 w_0&=(1.2,-0.8,0.6,0,0.4)^\top,\\
 w_1&=(1.2,0.6,-0.4,0,0.4)^\top,\\
 w_2&=(-0.8,0.6,-0.4,1.2,0.4)^\top.
\end{align*}
The $n_{ih}$ are independent standard normals and the $\xi_{ih}$ are independent uniform signs. All features, offsets, label noise and outlier signs stay fixed across periods. Only $w_\ell$ changes. Boundedness of the loss implies $\mathcal V_{600}\le2$. The experiment uses fixed parameters to study the response to changes.

\paragraph{Randomization}
For each seed from 0 through 19, spawn three independent pseudorandom streams for data and initialization, oracle draws, and batch indices. Center the ten Gaussian initial models by their sample mean and rescale them to $N^{-1}\sum_i\norm{x_{i,0}}^2=0.0025$. Within each seed the methods share data, initial models and corresponding random draws. Each query uses a new normalized Rademacher direction $z$ and independent noise $\zeta\sim\mathcal N(0,0.01^2)$. For $\mu=0.2$ the direction--value vector is $q=5z(f(x+\mu z)+\zeta)$. At each local step a random permutation supplies the first eight or sixteen distinct indices. The smaller batch is nested in the larger one.

\paragraph{Pairing across algorithms}
For each site and round, generate 128 independent direction--noise pairs. The first 64 initialize the table in each method that uses one. In the memory-free method with batch size 16 they supply the extra eight draws at each step. The second 64 supply the shared batch of eight in all local-step methods. The tracker uses both blocks for its two passes. This coupling shares randomness between methods while keeping each method's successive oracle draws independent.

\begin{table}[!t]
\centering
\caption{Query allocation per site and round in the paired study. The last column counts vectors sent on each directed link.}\label{tab:allocation}
\footnotesize
\setlength{\tabcolsep}{3pt}
\renewcommand{\arraystretch}{1.16}
\begin{tabular*}{\columnwidth}{@{\extracolsep{\fill}}lrrrr@{}}
\toprule
Method & Reset & Fresh & Total & Vectors\\
\midrule
VALUE-DFL & 64 & $8\times 8$ & 128 & 1\\
No memory, $b=16$ & 0 & $8\times 16$ & 128 & 1\\
No memory, $b=8$ & 0 & $8\times 8$ & 64 & 1\\
Neighbor averaging & 64 & $8\times 8$ & 128 & 1\\
Batched 1P-DSGT-NC & 0 & $2\times 64$ & 128 & 2\\
Isolated training & 64 & $8\times 8$ & 128 & 0\\
\bottomrule
\end{tabular*}
\end{table}

\begin{table*}[!t]
\centering
\caption{Means over 20 paired seeds per 200-round period. $G$ denotes the mean squared global gradient at deployment, evaluated on the current objective.}\label{tab:periods}
\footnotesize
\setlength{\tabcolsep}{7pt}
\renewcommand{\arraystretch}{1.10}
\begin{tabular}{@{}lrrrrrr@{}}
\toprule
 & \multicolumn{2}{c}{Rounds 0--199} & \multicolumn{2}{c}{Rounds 200--399} & \multicolumn{2}{c}{Rounds 400--599}\\
\cmidrule(lr){2-3}\cmidrule(lr){4-5}\cmidrule(l){6-7}
Method & Loss & $G$ & Loss & $G$ & Loss & $G$\\
\midrule
VALUE-DFL & 0.13854 & 0.01224 & 0.13960 & 0.01238 & 0.19684 & 0.01813\\
No memory, $b=16$ & 0.13361 & 0.01118 & 0.13719 & 0.01190 & 0.19740 & 0.01820\\
No memory, $b=8$ & 0.13533 & 0.01158 & 0.13740 & 0.01197 & 0.19802 & 0.01822\\
Neighbor averaging & 0.13751 & 0.01204 & 0.13859 & 0.01218 & 0.19615 & 0.01811\\
Batched 1P-DSGT-NC & 0.13338 & 0.01113 & 0.13487 & 0.01141 & 0.19721 & 0.01812\\
Isolated training & 0.17399 & 0.01842 & 0.18793 & 0.01926 & 0.26843 & 0.02103\\
\bottomrule
\end{tabular}
\end{table*}

\paragraph{Algorithms and budgets}
Table~\ref{tab:allocation} separates table construction from calls used directly in the updates. In the tracker row the two passes supply a single batched estimate per round.

VALUE-DFL uses $\tau=8$, $\eta=0.05$, $\rho=1$, $a=0.4$ and $\theta=0.05$. With $p_{i,0}=0$, the implementation evaluates the equivalent penalty recursion \MainEq{eq:penalty-recursion}. The 64 initialization queries and eight fresh batches of eight cost 128 queries per site per round. The memory-free methods retain the same graph correction and replace \MainEq{eq:v} with a fresh sample average. A batch of 16 spends the entire reset budget on current evaluations. A batch of eight preserves the number of fresh queries per step and halves the total query count.

Neighbor averaging and isolated training retain the initialization and memory updates and omit the penalty. Neighbor averaging applies $W=I-L_G/4$ to the endpoints on the ring, with $L_G$ its unweighted Laplacian. Isolated training retains the endpoints locally. The batched tracker adapts 1P-DSGT-NC (Mhanna and Assaad, main reference~[14]) to the same 128 queries by averaging two independent full passes at each deployment. Stack these averages row-wise in $g_k$. With $Y_0=g_0$ its updates are
\begin{align*}
 X_{k+1}&=W(X_k-8\eta Y_k),\\
 Y_{k+1}&=WY_k+g_{k+1}-g_k .
\end{align*}
The tracker uses $g_{k+1}$ only after deployment at $k+1$ and omits the unused final estimate. It sends a model update and a tracker vector per link. This accounts for the factor of two in payload in Table~\MainRef{tab:paired}.

\paragraph{Interpretation of the controls}
Comparing VALUE-DFL with isolated training holds the local estimator fixed and measures the joint effect of the penalty and communication. Neighbor averaging exchanges the same number of vectors, allowing a comparison of the two coordination rules. The two memory-free methods hold the edge rule fixed. Only the larger of their batches matches the full query cost of VALUE-DFL. The smaller batch measures the effect of removing the table while keeping each local step's fresh sample size unchanged.

\subsection{Deployed loss and uncertainty}
Before any round-$k$ queries, evaluate $N^{-1}\sum_iF_k(x_{i,k})$ and the analogous mean of $\norm{\nabla F_k(x_{i,k})}^2$. Each evaluation uses the complete global objective with all 640 records. This costs $600\times10\times640=3{,}840{,}000$ component evaluations per method and seed for joint loss and gradient scoring. These offline scores and derivatives are withheld from the learning algorithms. Average over rounds within each seed, then over seeds. For seed-level differences $d_j$ (VALUE-DFL minus comparator), report $\bar d\pm t_{0.975,19}s_d/\sqrt{20}$ with sample standard deviation $s_d$. These pointwise intervals use seeds as independent units and carry no multiplicity adjustment.

The mean loss gap between VALUE-DFL and the equal-cost memory-free method varies across periods, as shown in Table~\ref{tab:periods} and Fig.~\ref{fig:loss-paired}. At equal cost, the mean loss gap starts at $0.00493$ and falls to $0.00240$ after the first shift. Its sign reverses after the second shift ($-0.00056$), with an interval spanning zero. Across all 600 rounds, the squared-gradient gap is $0.00049$ with a paired interval of $[0.00013,0.00085]$. The corresponding loss interval includes zero. The mean loss for the tracker is slightly lower than for the two equal-cost edge methods, at twice their transmission volume. These estimates concern a specific switching process and tuning.

\subsection{Checking the conditional variance criterion}
Every tenth round, starting at $k=0$, record the VALUE-DFL state just before steps $t=0$ and $t=7$. At each site and state compute the conditional mean exactly by summing over $\mathcal Z=\{-1,1\}^5/\sqrt{5}$. Specifically,
\begin{equation*}
 M_h=\frac{5}{32}\sum_{z\in\mathcal Z} z f_{i,h,k}(\phi_{i,k}^t+\mu z).
\end{equation*}
Centering removes the observation noise in this expectation. The exact sum is evaluated offline and has no effect on the subsequent queries. Compare the table with a fresh batch of eight at that same state via Remark~\MainRef{rem:criterion}. The 12,000 site observations at each step have mean excess trace variance $0.25609$ at $t=0$ and $0.25547$ at $t=7$. All observed differences are positive. Observations along each of the 20 trajectories are correlated.

The diagnostic compares two estimators at identical states with the same number of fresh queries. It isolates the contribution of the stored entries. The equal-cost comparison in Table~\MainRef{tab:paired} doubles the fresh batch after removing the reset. Its loss differences include subsequent changes in the optimization trajectory. The effect on variance may differ at other noise levels or under other component distributions.